\documentclass[final,5p,times,twocolumn]{elsarticle}

\usepackage{amsmath,amssymb}
\usepackage{graphicx}
\usepackage{booktabs}
\usepackage{adjustbox}
\usepackage{xcolor}
\usepackage[hidelinks]{hyperref}
\usepackage{orcidlink}

\usepackage{xurl}
\makeatletter
\def\ps@pprintTitle{\let\@oddhead\@empty\let\@evenhead\@empty
  \def\@oddfoot{\reset@font\hfil\thepage\hfil}\let\@evenfoot\@oddfoot}
\makeatother

\begin{document}
\begin{frontmatter}

\title{Electrode-level artifact simulation and corruption-aware gated reconstruction of the 12-lead ECG, with real-noise and paper-ECG external validation}

\author[a]{Sanjoy Das Joy\,\orcidlink{0009-0000-3319-4540}\corref{cor1}}
\ead{sanjoy.cse20@gmail.com}
\author[a]{Arfatul Islam Asif\,\orcidlink{0009-0002-5032-2895}}
\author[a]{Unayes Ahmed Khan\,\orcidlink{0009-0006-8711-4159}}
\author[b]{Anupam Kumar Bairagi\,\orcidlink{0000-0003-1639-1301}}
\author[b]{Abdullah Al Noman\,\orcidlink{0000-0001-7537-1402}}
\author[a]{Mohammad Shahidur Rahman\,\orcidlink{0000-0001-5635-4105}}
\cortext[cor1]{Corresponding author.}

\affiliation[a]{organization={Department of Computer Science and Engineering, Shahjalal University of Science and Technology},
  city={Sylhet}, postcode={3114}, country={Bangladesh}}
\affiliation[b]{organization={Computer Science and Engineering Discipline, Khulna University},
  city={Khulna}, postcode={9208}, country={Bangladesh}}

\begin{abstract}
Deep learning denoisers for the electrocardiogram (ECG) are trained on noise added to individual leads, whereas real artifacts
arise at the electrodes and reach the leads through the lead equations. We present a simulator that generates seven artifact
mechanisms, including lead-off and cable reversal, on the electrodes and projects them exactly to the 12 leads with per-lead and
per-electrode severity. On it we build CAG-UNet, a corruption-aware gated U-Net in which a Monte Carlo dropout estimate of where a
record is corrupted conditions the reconstruction through gating and feature-wise linear modulation. Four training noise models
were compared in two architectures, with an analysis plan fixed before a single PTB-XL test evaluation. Every denoiser removed
almost only the noise it was trained on. On 517 real noisy recordings, electrode-level training removed more noise than additive
training in both architectures, mainly through lead-off and Wilson-terminal propagation. On electrode-level artifacts, CAG-UNet
reduced per-record RMSE by 4.1\% and 8.5\% versus an unconditioned network and a multi-lead U-Net; a three-seed ablation located
the gain in the conditioning. Its corruption output ranked annotated noisy leads in real records (AUROC 0.784), and keeping its
80\% most trusted leads cut their error by 26\%, close to an oracle. A frozen classifier's macro AUROC rose from 0.906 to 0.921
under simulated artifacts (clean signal 0.925), but not significantly under real noise. On 397 photographed paper ECGs from
Bangladesh, digitized heart rate agreed with the devices (ICC 0.95) and a distortion-robust classifier reached macro AUROC 0.836
against device diagnoses.
\end{abstract}

\end{frontmatter}

\section{Introduction}
\label{sec:intro}

Cardiovascular diseases are the leading cause of death worldwide \cite{who2025}, and the 12-lead electrocardiogram (ECG) remains
the most widely used test for their diagnosis \cite{kligfield2007}. Its diagnostic value depends on signal quality. Electrode
motion, loose or dry contacts, muscle activity and powerline interference corrupt a substantial share of clinical and ambulatory
recordings; they cause false alarms in monitoring \cite{drew2014}, distort the waveform features on which automated
interpretation relies, and, in the case of swapped cables, produce patterns that mimic disease \cite{batchvarov2007}. Reliable
artifact removal is therefore a prerequisite for both clinical reading and automated analysis \cite{rahman2025blind}.

Deep learning has become the dominant approach to ECG denoising. Convolutional denoising autoencoders \cite{chiang2019},
learned filter banks \cite{romero2021}, U-Net variants \cite{hu2024lunet}, wavelet-integrated networks \cite{jin2024wavelet},
attention-based autoencoders \cite{chorney2023,chen2024} and, most recently, diffusion and autoregressive generative models
\cite{li2024descod,li2026tfcdiff,qiu2026arire,viriyasaranon2026} have steadily improved reconstruction error on benchmark data.
Almost all of these methods share one training convention: segments of the MIT-BIH Noise Stress Test Database (NSTDB)
\cite{moody1984,goldberger2000} are added to clean leads, usually one lead at a time. This convention does not reflect how
artifacts arise. A real artifact originates at an individual electrode, for example a loosening contact, a moving cable or an
impedance mismatch that converts mains interference into a differential signal, and reaches every lead that uses that electrode
through fixed lead equations, including all chest leads through the Wilson central terminal (WCT). A detached electrode or a
reversed cable creates patterns across leads that no additive model can produce. Dipole-level noise models \cite{sameni2007}
introduce inter-lead correlation but not electrode physics; circuit-level impedance noise models for dry electrodes
\cite{kim2025impedance} and artifact extraction from real recordings \cite{galeotti2018} remain single-channel and provide no
per-electrode ground truth. As a result, the gap between synthetic training noise and real recordings is usually acknowledged as a
limitation rather than measured.

A second gap concerns what a denoiser reports. Current networks return a clean-looking signal without indicating which leads or
segments they could not repair. Signal-quality indices \cite{clifford2012,orphanidou2015,satija2018}, noise localization
\cite{hu2024lunet} and uncertainty-aware models \cite{wang2025,vranken2021} show that such information is clinically useful, but
it is rarely learned from a ground truth of where the artifact actually is, and rarely used to steer the reconstruction itself.

This work addresses both gaps. We ask three questions: (i) does the noise model used for training determine what a denoiser
removes from real recordings; (ii) does a network that estimates where a recording is corrupted, and uses that estimate,
reconstruct it better; and (iii) do the conclusions hold for diagnostic information and outside the training database, including
paper ECGs photographed in a low-resource setting? The main contributions are:

\begin{itemize}
  \item \textbf{An electrode-level artifact simulator.} Motion, muscle, baseline, impedance-mismatch powerline, right-leg-drive
  failure, lead-off and cable reversal are generated on the ten electrodes and projected exactly to the 12 leads. The simulator
  provides a per-electrode and per-lead severity ground truth and was tuned for realism on a real-noise development set only.
  \item \textbf{A noise-model generalization study.} Four training noise models (additive, dipole-level, electrode-level and mixed)
  are crossed with three simulated test noises and with 517 real noisy recordings, in two architectures, with a component
  ablation that identifies which simulated mechanisms transfer to real noise.
  \item \textbf{CAG-UNet, a corruption-aware gated U-Net.} A Monte Carlo dropout estimator predicts per-lead and per-electrode
  corruption, and the estimate conditions the reconstruction through a gated input path, feature-wise linear modulation at the
  bottleneck and a prior on a corrected/completed output blend. A three-seed ablation compares the conditioning variants, and the corruption
  output is validated against technicians' noisy-lead annotations.
  \item \textbf{Clinical and external evaluation.} Diagnostic information is measured with a frozen benchmark classifier, interval
  accuracy is assessed against reference values, and a new cohort of 397 photographed paper ECGs from a
  hospital in Bangladesh (available to researchers on request) is digitized and compared with the devices' own measurements and diagnoses.
  Because its distortions arise from photography and trace digitization rather than from electrode contact, the cohort also shows
  what an electrode-level denoiser cannot correct.
\end{itemize}

All hypotheses, metrics and the statistical plan were fixed before the test data were opened, and the test set was evaluated
once; negative results are reported alongside positive ones. The remainder of the paper is organized as follows.
Section~\ref{sec:related} reviews related work. Section~\ref{sec:sim} describes the simulator and Section~\ref{sec:model} the
reconstruction network. Section~\ref{sec:setup} gives the experimental setup, Section~\ref{sec:results} the results, and
Sections~\ref{sec:discussion}--\ref{sec:conclusion} the discussion, limitations and conclusion; the appendices give
the digitization details, the interval analyses and the projection of the outputs onto valid 12-lead signals.

\section{Related work}
\label{sec:related}

\subsection{Noise models for ECG denoising}
The NSTDB \cite{moody1984} provides baseline wander (BW), muscle artifact (MA) and electrode motion (EM) recordings taken from
ambulatory electrodes placed where the ECG was barely visible. Added to clean records of the MIT-BIH or QT databases at fixed or
random signal-to-noise ratios (SNR), it has defined the standard benchmark for two decades \cite{romero2021,li2024descod}.
Because each segment is added independently to a lead, the resulting noise violates the Einthoven and Goldberger relations that
a recorded 12-lead ECG satisfies, and it cannot represent faults of a single electrode. Model-based alternatives generate
synthetic ECG and noise \cite{mcsharry2003} or project noise as a three-dimensional dipole through the inverse Dower transform
\cite{sameni2007,edenbrandt1988}, which restores inter-lead correlation but still places the artifact in the heart's dipole rather
than at the electrodes. Galeotti and Scully \cite{galeotti2018} extract realistic artifacts from real recordings; Tian et al.
\cite{tian2022} model textile-electrode noise; and Kim et al. \cite{kim2025impedance} add circuit-level amplifier, thermal and
flicker noise for dry-contact wearables. To our knowledge, no published noise model simulates artifacts per electrode, projects
them through the exact lead equations and returns a time-resolved ground truth of which electrodes and leads are corrupted.

\subsection{Deep learning ECG denoisers}
Fully convolutional denoising autoencoders \cite{chiang2019} and DeepFilter \cite{romero2021} established deep denoising on
NSTDB-corrupted QT-database records. Later work added U-Net structures and multi-task noise localization \cite{hu2024lunet},
wavelet-domain down-sampling \cite{jin2024wavelet}, convolutional block attention \cite{chorney2023} and Transformer encoders
\cite{chen2024}. Generative approaches now lead benchmark tables: DeScoD-ECG \cite{li2024descod} applies conditional score-based
diffusion, TFCDiff \cite{li2026tfcdiff} adds time--frequency complementary diffusion and tests on paired real muscle noise, and
autoregressive generators \cite{qiu2026arire,viriyasaranon2026} follow. Table~\ref{tab:prior} summarizes representative methods.
Nearly all operate on single leads, are trained on additive NSTDB noise, and are evaluated mainly on simulated noise.

\begin{table*}[!tbp]
\centering
\footnotesize
\setlength{\tabcolsep}{4pt}
\caption{Representative deep ECG denoisers compared with this work (n.r.: not reported in a form we could verify).}
\label{tab:prior}
\begin{adjustbox}{max width=\linewidth}
\begin{tabular}{lllllll}
\toprule
Method & Year & Architecture & Input & Leads & Training noise & Evaluation beyond simulated noise \\ \midrule
DeepFilter \cite{romero2021} & 2021 & multi-kernel filter network & 512 samples, 360\,Hz & 1 & NSTDB baseline wander & none \\
CBAM-DAE \cite{chorney2023} & 2023 & attention autoencoder & 512 samples & 1 & NSTDB bw/em/ma, equal weights & n.r. \\
DeScoD-ECG \cite{li2024descod} & 2024 & score-based diffusion & 512 samples, 360\,Hz & 1 & NSTDB, amplitude 0.2--2.0 & none \\
TCDAE \cite{chen2024} & 2024 & convolutional DAE + Transformer & 512 samples, 360\,Hz & 1 & bw/em/ma mixture, $-$6 to 18\,dB & R-peak detection (Icentia11k) \\
TFCDiff \cite{li2026tfcdiff} & 2026 & time--frequency diffusion & 3,600 samples, 360\,Hz & 1 & random mixture, intensity 0.2--2 & paired real EMG (SimEMG) \\
\textbf{CAG-UNet (ours)} & 2026 & gated, FiLM-conditioned U-Net & 5,000 samples, 500\,Hz & \textbf{12} & additive, dipole, \textbf{electrode-level}, mixed & 517 real noisy records; 397 paper ECGs \\
\bottomrule
\end{tabular}
\end{adjustbox}
\end{table*}

\subsection{Signal quality, uncertainty and conditioning}
Signal-quality indices \cite{clifford2012,orphanidou2015} and noise classifiers \cite{satija2018} decide whether a segment is
usable, and noise-detect-and-drop strategies can outperform blind filtering before automated analysis \cite{rahman2025blind}.
Uncertainty estimation has been studied for ECG classification \cite{vranken2021} and multi-task monitoring \cite{wang2025}.
Feature-wise linear modulation (FiLM) \cite{perez2018} is an established way to condition a network on side information. We
combine these ideas: the corruption estimate is supervised by a simulator ground truth and then used to condition the
reconstruction, rather than only to accept or reject segments.

\subsection{Paper ECG digitization}
A large share of the world's ECGs exists only on paper, particularly in low-resource settings. The PhysioNet Challenge 2024
\cite{reyna2024}, the ECG-Image-Kit \cite{shivashankara2024}, Open-ECG-Digitizer \cite{stenhede2026} and image-based classifiers
\cite{sangha2022,patchecg2025} have advanced digitization and classification from images, mostly on synthetic images or on cohorts
from high-income countries. External validation on photographed printouts from South Asia, with agreement against the devices'
own printed measurements, is rare.

\section{Electrode-level artifact simulator}
\label{sec:sim}

\begin{figure*}[!tbp]
\centering
\includegraphics[width=0.86\linewidth,height=0.78\textheight,keepaspectratio]{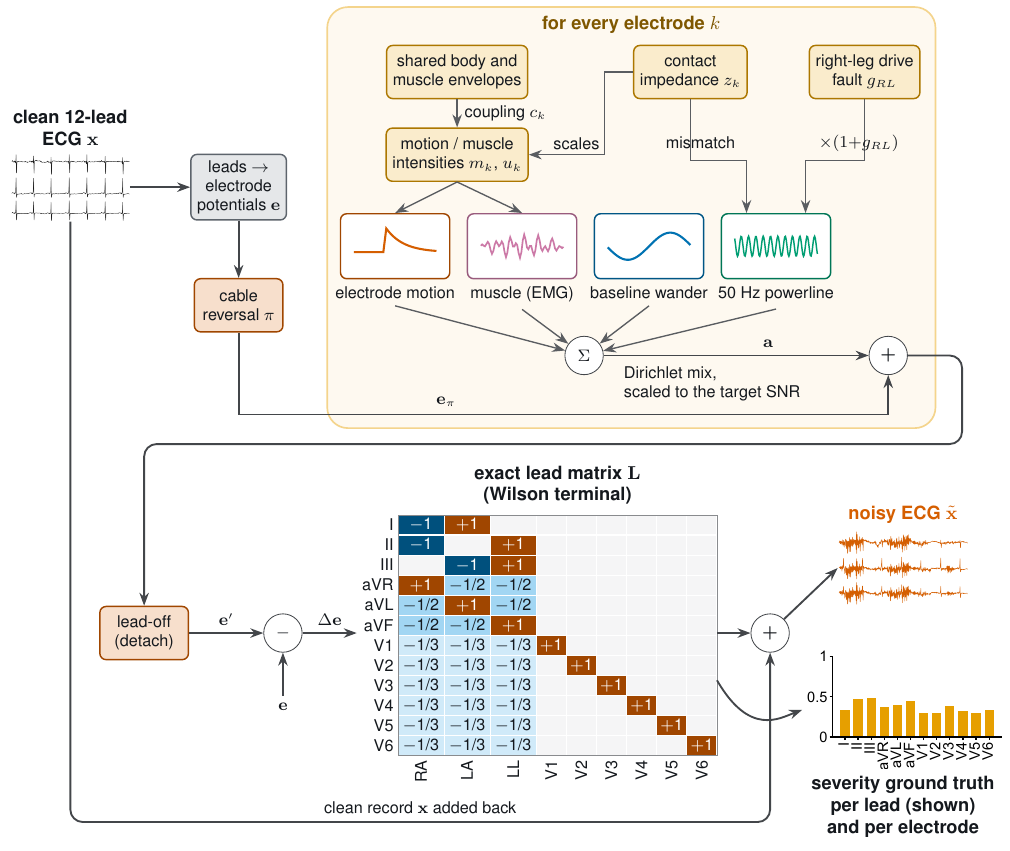}
\caption{Electrode-level artifact simulator. The clean record $\mathbf{x}$ is converted to electrode potentials $\mathbf{e}$, which a cable reversal may permute ($\mathbf{e}_{\pi}$). The contact impedance $z_k$ scales the motion and muscle intensities and sets the powerline mismatch, a right-leg-drive fault amplifies the powerline pickup, and the four artifacts are mixed and scaled to the target SNR ($\mathbf{a}$). Lead-off then replaces detached electrodes, giving $\mathbf{e}'$. Only the change $\mathbf{e}'-\mathbf{e}$ is projected through the lead matrix $\mathbf{L}$ and added to the clean record (Eqs.~(\ref{eq:proj})--(\ref{eq:sev})), giving $\tilde{\mathbf{x}}$ and the severity ground truth per lead and electrode.}
\label{fig:simulator}
\end{figure*}

Fig.~\ref{fig:simulator} shows the simulator. It converts a clean record to electrode potentials, corrupts every electrode with a
contact-dependent mixture of artifacts, applies structural failures, and projects the result back to the 12 leads.

\subsection{From leads to electrodes and back}
\begin{figure*}[!tbp]
\centering
\includegraphics[width=1.0\linewidth,height=0.78\textheight,keepaspectratio]{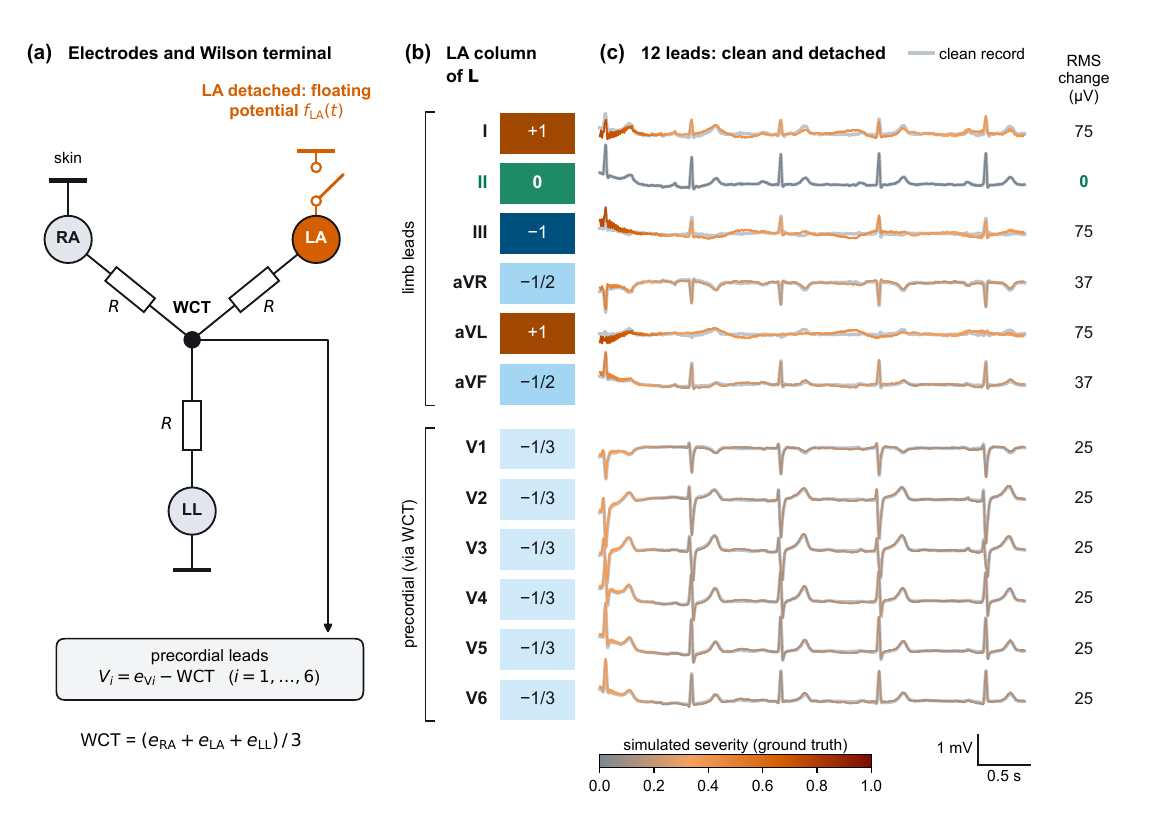}
\caption{Why artifacts must be simulated at the electrodes. (a) Limb electrodes (RA, LA, LL) joined through equal resistors to the Wilson central terminal (WCT), with the left-arm contact (LA) open (detached). (b) The LA column of the exact electrode-to-lead matrix $\mathbf{L}$ (Eq.~(\ref{eq:proj}); positive weights in orange, negative in blue, zero in green): every lead except lead II couples to LA, including all six precordial leads with weight $-1/3$ through the WCT. (c) Resulting device-filtered 12-lead traces on a clean PTB-XL record overlaid on the clean reference (light gray), with the per-lead RMS change ($\mu$V) on the right scaling directly with $|L_{\ell,\mathrm{LA}}|$ (75, 37, 25 and 0\,$\mu$V). Because the device filter removes much of the slow floating potential, affected leads differ from the clean record in amplitude and morphology rather than appearing flat, while lead II remains unchanged. Color: simulated lead severity of the filtered difference (Eq.~(\ref{eq:sev})).}
\label{fig:physics}
\end{figure*}

A clean record $\mathbf{x}\in\mathbb{R}^{T\times 12}$ ($T=5000$, 10\,s at 500\,Hz) is converted to the potentials
$\mathbf{e}\in\mathbb{R}^{T\times 9}$ of the nine signal electrodes (RA, LA, LL, V1--V6) in the gauge in which the WCT is zero, using leads I, II and V1--V6:
\[
\begin{gathered}
e_{\mathrm{RA}}=-\tfrac13\,(x_{\mathrm{I}}+x_{\mathrm{II}}),\quad
e_{\mathrm{LA}}=\tfrac13\,(2x_{\mathrm{I}}-x_{\mathrm{II}}),\quad
e_{\mathrm{LL}}=\tfrac13\,(2x_{\mathrm{II}}-x_{\mathrm{I}}),\\
e_{\mathrm{V}i}=x_{\mathrm{V}i}\quad(i=1,\ldots,6).
\end{gathered}
\]
After corruption, only the change of the electrode potentials is projected back with the exact electrode-to-lead matrix
$\mathbf{L}\in\mathbb{R}^{12\times 9}$, which contains the limb-lead differences, the augmented leads and the $-\tfrac13$ WCT
entries of the precordial leads:
\begin{equation}
\tilde{\mathbf{x}}(t)=\mathbf{x}(t)+\mathbf{L}\big(\mathbf{e}'(t)-\mathbf{e}(t)\big).
\label{eq:proj}
\end{equation}
Every row of $\mathbf{L}$ sums to zero, so any disturbance common to all electrodes cancels, and an artifact on one electrode
appears exactly in the leads that use it (Fig.~\ref{fig:physics}).

\subsection{Contact state}
Each record draws a log-normal contact impedance per electrode,
\begin{equation}
z_k=\frac{\exp(\eta_k)}{\tfrac19\sum_j\exp(\eta_j)},\qquad \eta_k\sim\mathcal{N}(0,0.5^2),
\label{eq:imp}
\end{equation}
where a large $z_k$ marks a poorly attached electrode. Body motion and muscle activity are modeled with two-state (off/on) Markov
envelopes: shared body envelopes $b(t)$ and $g(t)$ reach each electrode through a coupling $c_k$, and local episodes $l_k(t)$,
$h_k(t)$ affect single electrodes. The motion and muscle intensities of electrode $k$ are
\begin{equation}
\begin{gathered}
m_k(t)=z_k\big(0.15+c_k\,b(t)+l_k(t)\big),\\
u_k(t)=z_k^{0.5}\big(0.15+c_k\,g(t)+h_k(t)\big),
\end{gathered}
\label{eq:intens}
\end{equation}
so that a poor contact amplifies motion artifacts far more than muscle noise. With probability 0.15 per record the right-leg drive
is faulty, and a common-mode gain $g_{RL}\sim\mathcal{U}(1,4)$ is drawn ($g_{RL}=0$ otherwise).

\subsection{Additive mechanisms and severity control}
Four artifacts act on each electrode. Electrode motion and muscle noise are separate unit-variance NSTDB windows $n^{em}_k$,
$n^{ma}_k$ modulated by the intensities of Eq.~(\ref{eq:intens}); baseline wander is an NSTDB window $n^{bw}_k$ plus a respiratory
sinusoid (frequency $f_r\sim\mathcal{U}(0.15,0.4)$\,Hz, random phase $\varphi_k$) with amplitude $\kappa_k=0.7$ on the chest and
$0.3$ on the limb electrodes; and powerline interference is a 50\,Hz common-mode voltage $v_{cm}(t)$ with frequency jitter,
amplitude modulation and a third harmonic, picked up in proportion to contact impedance:
\begin{equation}
\begin{gathered}
a^{mot}_k=n^{em}_k\,m_k,\qquad a^{emg}_k=n^{ma}_k\,u_k,\qquad a^{pl}_k=z_k(1+g_{RL})\,v_{cm},\\
a^{bw}_k(t)=z_k^{0.5}\big(n^{bw}_k(t)+\kappa_k\sin(2\pi f_r t+\varphi_k)\big).
\end{gathered}
\label{eq:art}
\end{equation}
Because $\mathbf{L}$ cancels common-mode signals, only the impedance mismatch between the electrodes of a lead produces mains
interference, which is the physical mechanism of powerline artifacts. The four components are mixed with shares
$\mathbf{w}\sim\mathrm{Dirichlet}(4,1,0.3,0.1)$ (baseline, motion, muscle, powerline) and scaled so that the projected artifact
meets a target total SNR,
\begin{equation}
\mathbf{a}=\lambda\sum_c \mathbf{a}^{c}\sqrt{\frac{w_c\,P_{\mathrm{target}}}{\overline{(\mathbf{L}\mathbf{a}^c)^2}}},\qquad
P_{\mathrm{target}}=\frac{\overline{\mathbf{x}^2}}{10^{\mathrm{SNR}/10}},
\label{eq:snr}
\end{equation}
where $\overline{(\cdot)^2}$ is the mean square over time and leads, and the scalar $\lambda$ rescales the sum so that the power of
$\mathbf{L}\mathbf{a}$ equals $P_{\mathrm{target}}$ exactly (cross-terms between components otherwise make the power of the sum
differ from the sum of the powers). The SNR is drawn from a table
shared by all noise models in this study: 70\% uniform in 5--30\,dB and 30\% uniform in $-5$ to 5\,dB.

\subsection{Structural failures}
With probability 0.15 per record one electrode (or, in 15\% of events, two) detaches. Its potential is replaced by a floating
potential $f_k(t)$, a slow random walk with 50\,Hz pickup and noise clipped at an amplifier rail of $\pm5$\,mV, through a
detachment indicator $d_k(t)\in[0,1]$ with smoothed edges. With probability 0.04 a cable reversal (LA--RA, LA--LL, RA--LL or
adjacent precordial) permutes the electrodes ($\pi$) before the artifacts are added:
\begin{equation}
e'_k(t)=\big(1-d_k(t)\big)\big(e_{\pi(k)}(t)+a_k(t)\big)+d_k(t)\,f_k(t).
\label{eq:fail}
\end{equation}
A detached precordial electrode thus corrupts one lead, while a detached limb electrode corrupts five limb leads and, through the
WCT, all six precordial leads.

\subsection{Ground truth}
The simulator returns the severity of every lead and electrode over time, defined from the centered 1\,s moving RMS of the artifact
relative to the amplitude of the clean recording,
\begin{equation}
\begin{gathered}
s(t)=1-\exp\!\left(-\frac{\mathrm{RMS}_{1\,\mathrm{s}}(\text{artifact})(t)}{r}\right),\\
r=\max\!\big(\mathrm{median}_\ell\,\mathrm{RMS}(x_\ell),\,0.02\ \mathrm{mV}\big).
\end{gathered}
\label{eq:sev}
\end{equation}
A severity of 0.63 means that the local artifact RMS equals the typical clean amplitude; it approaches 1 for a detached electrode
or a reversed lead. Lead severity is computed from the device-filtered difference between corrupted and clean signals and serves as
the training target of the corruption estimator (Section~\ref{sec:model}). The electrode severities apply Eq.~(\ref{eq:sev}) to the
change $\mathbf{e}'-\mathbf{e}$ of the nine signal electrodes, taken before the device filter and after removing at each instant its
median over the electrodes, so that a disturbance common to all electrodes does not count. The tenth electrode, the right-leg
drive (RL), has no column in $\mathbf{L}$; its severity is constant over a record,
$s^{el}_{\mathrm{RL}}=1-\exp(-g_{RL})$, and therefore zero without a drive fault.

\subsection{Realism tuning}
The component mixture and severity were tuned only on a real-noise development set (Section~\ref{sec:data}). On a second
development subset of 258 matched pairs, a classifier trained to separate real from simulated noisy records lost discriminative
power after tuning (AUC 0.723 to 0.679), and the mean Kolmogorov--Smirnov distance of signal statistics fell from 0.206 to 0.172.
Only the component mixture (the Dirichlet weights of Eq.~(\ref{eq:snr})) and the severity table were tuned in this way. The
contact-state constants, the 0.15 floors of Eq.~(\ref{eq:intens}), the lead-off and cable-reversal probabilities and the reference
floor of Eq.~(\ref{eq:sev}) were set by hand to plausible ranges and were not fitted; the component ablation
(Section~\ref{sec:ablation}) measures how much each mechanism contributes to real-noise transfer. An earlier realism check of the
untuned simulators had used noise statistics of the real-noise test records as reference; it involved no model and no tuning, and
it was replaced by the tuning-only split before the simulator was tuned and before any reported model was trained.

\section{CAG-UNet: corruption-aware gated reconstruction}
\label{sec:model}

\subsection{Problem formulation}
\begin{figure*}[!tbp]
\centering
\includegraphics[width=1.0\linewidth,height=0.78\textheight,keepaspectratio]{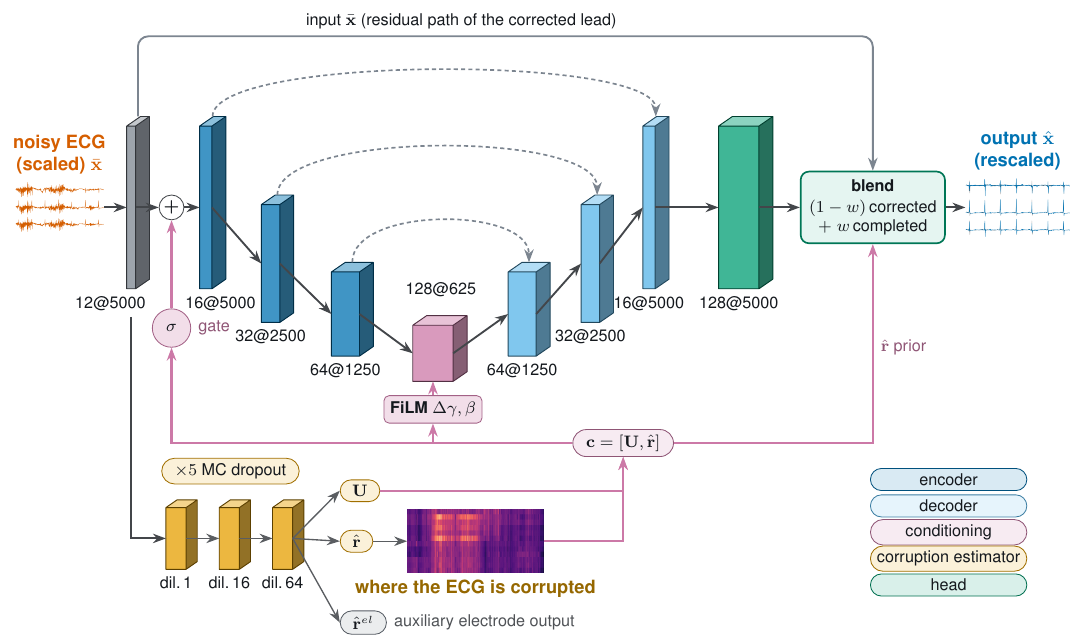}
\caption{Architecture of CAG-UNet: robust input scaling, Monte Carlo dropout corruption estimator with lead and electrode heads, four-level U-Net trunk with gated input conditioning and FiLM at the bottleneck, and the corrected/completed output blend with the corruption prior. The exact head wiring is given in Fig.~\ref{fig:blocks}d.}
\label{fig:network}
\end{figure*}

\begin{figure*}[!tbp]
\centering
\includegraphics[width=1.0\linewidth,height=0.78\textheight,keepaspectratio]{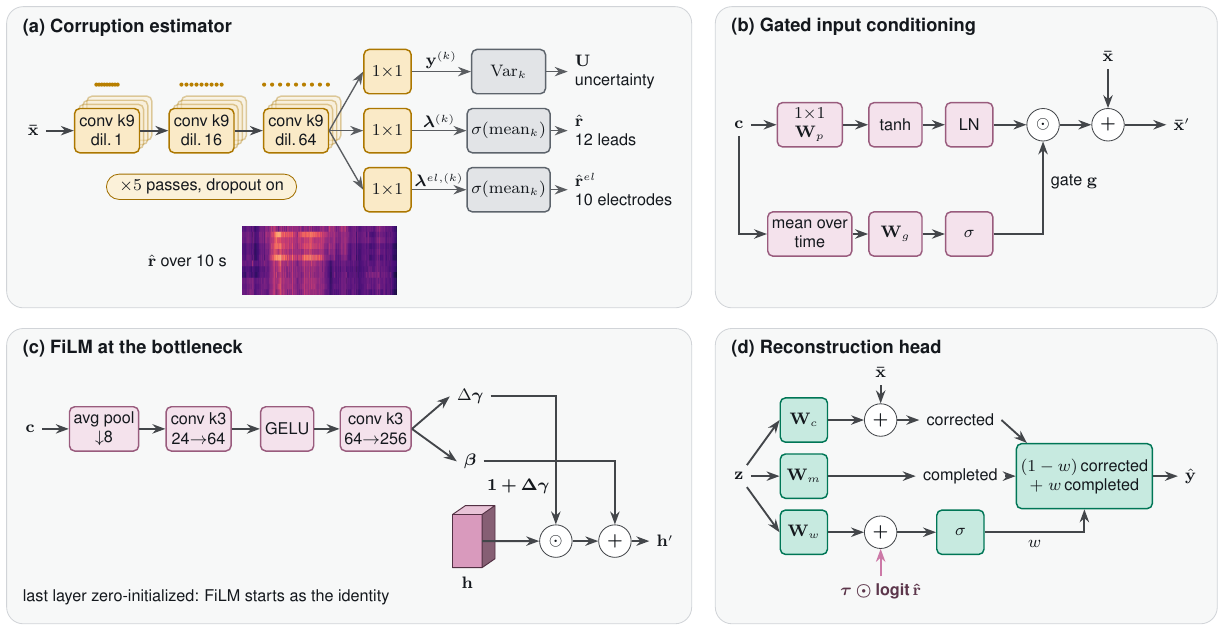}
\caption{Building blocks of CAG-UNet. (a) Corruption estimator (Eq.~(\ref{eq:mc})). (b) Gated input conditioning (Eq.~(\ref{eq:gate})). (c) FiLM at the bottleneck (Eq.~(\ref{eq:film})). (d) Reconstruction head (Eq.~(\ref{eq:head})).}
\label{fig:blocks}
\end{figure*}

Given a corrupted record $\tilde{\mathbf{x}}$, the network outputs a reconstruction $\hat{\mathbf{x}}\approx\mathbf{x}$ and an
estimate $\hat{\mathbf{r}}\in[0,1]^{T\times12}$ of where the record is corrupted. All twelve leads and the full 10\,s are processed
jointly, so that clean leads and clean beats can inform the repair of corrupted ones. No clean reference is available at test time:
the input is scaled with statistics of the input itself,
\begin{equation}
\begin{gathered}
\bar x_{t,\ell}=\frac{\tilde x_{t,\ell}-o_\ell}{q},\qquad o_\ell=\mathrm{median}_t\,\tilde x_{t,\ell},\\
q=\max\!\big(\mathrm{median}_\ell\,\mathrm{IQR}_t(\tilde x_{t,\ell}),\ 0.01\ \mathrm{mV}\big),
\end{gathered}
\label{eq:scale}
\end{equation}
and the output is mapped back to millivolts by inverting Eq.~(\ref{eq:scale}); $\bar{\mathbf{x}}$ denotes this scaled input. Fig.~\ref{fig:network} shows the network and
Fig.~\ref{fig:blocks} its building blocks.

\subsection{Corruption estimator}
A small convolutional network with three dilated convolutions (kernel 9, 48 channels, ReLU, dropout 0.15, dilations 1, 16 and 64;
receptive field 649 samples, 1.3\,s) runs $K=5$ times with dropout active (Monte Carlo dropout). Three $1\times1$ heads give, for
each pass $k$, a rough reconstruction $\mathbf{y}^{(k)}$ and lead and electrode logits $\boldsymbol{\lambda}^{(k)}$,
$\boldsymbol{\lambda}^{el,(k)}$. The estimator forms an uncertainty map and the corruption estimates
\begin{equation}
U_{t,\ell}=1-\exp\!\Big(-\frac{\mathrm{Var}_k\,y^{(k)}_{t,\ell}}{\bar v+\epsilon}\Big),\qquad
\hat r_{t,\ell}=\sigma\Big(\tfrac1K\textstyle\sum_k\lambda^{(k)}_{t,\ell}\Big),
\label{eq:mc}
\end{equation}
with $\bar v$ the mean variance over the record, and $\hat{\mathbf{r}}^{el}$ obtained likewise for the ten electrodes. The
corruption heads are trained with binary cross-entropy against the simulator's lead and electrode severities (Eq.~(\ref{eq:sev})),
which act as soft labels.

\subsection{U-Net trunk}
The trunk is a four-level 1-D U-Net \cite{ronneberger2015} with 16, 32, 64 and 128 channels. Each level has two convolutions
(kernel 9) with GroupNorm and GELU followed by a stride-2 convolution; the 128-channel bottleneck operates at $T/8=625$ steps.
The decoder uses nearest-neighbor up-sampling, a convolution (kernel 5) and concatenation with the skip connection of the same
level; a $1\times1$ convolution maps the full-resolution features to a 128-dimensional latent sequence $\mathbf{z}$. The same
trunk is used by all model variants and by the multi-lead U-Net baseline, so that differences between them cannot be attributed to
the backbone.

\subsection{Corruption-aware conditioning}
The conditioning map $\mathbf{c}=[\mathbf{U},\hat{\mathbf{r}}]\in\mathbb{R}^{T\times24}$ enters the network in three places.

\textit{Gated input conditioning.} The map is projected to one value per lead and time and added to the input through a gate per
lead, computed from the record-level summary of $\mathbf{c}$:
\begin{equation}
\bar{\mathbf{x}}'_t=\bar{\mathbf{x}}_t+\mathbf{g}\odot\mathrm{LN}\big(\tanh(\mathbf{W}_p\mathbf{c}_t)\big),\qquad
\mathbf{g}=\sigma\Big(\mathbf{W}_g\,\tfrac1T\textstyle\sum_t\mathbf{c}_t\Big)\in(0,1)^{12}.
\label{eq:gate}
\end{equation}

\textit{Feature-wise linear modulation at the bottleneck.} The map is average-pooled to the bottleneck rate, and a small network
(convolution $24\to64$, kernel 3, GELU, convolution $64\to256$, kernel 3) produces a scale and a shift for every bottleneck channel
and time step \cite{perez2018}:
\begin{equation}
\mathbf{h}'=\mathbf{h}\odot\big(1+\Delta\boldsymbol{\gamma}(\mathbf{c}_{\downarrow8})\big)+\boldsymbol{\beta}(\mathbf{c}_{\downarrow8}).
\label{eq:film}
\end{equation}
Its last layer is zero-initialized, so FiLM starts as the identity. Acting at the bottleneck lets the corruption estimate change how
the whole record is represented, for example by down-weighting features of a detached electrode across several beats.

\textit{Corrected/completed output blend.} Three linear maps of the latent give a corrected lead (a residual correction of the
input), a completed lead rebuilt from the shared latent and hence from all leads, and a per-lead, per-sample weight that blends
them; the detached corruption estimate enters the weight as a prior through a learned per-lead scale $\boldsymbol{\tau}$:
\begin{equation}
\begin{aligned}
\hat{\mathbf{y}}_t&=(1-\mathbf{w}_t)\odot(\bar{\mathbf{x}}_t+\mathbf{W}_c\mathbf{z}_t)+\mathbf{w}_t\odot\mathbf{W}_m\mathbf{z}_t,\\
\mathbf{w}_t&=\sigma\big(\mathbf{W}_w\mathbf{z}_t+\mathbf{b}_w+\boldsymbol{\tau}\odot\mathrm{logit}(\hat{\mathbf{r}}_t)\big).
\end{aligned}
\label{eq:head}
\end{equation}
Here $\hat{\mathbf{y}}$ is the output in the scaled space; the reconstruction $\hat{\mathbf{x}}$ in millivolts follows by
inverting Eq.~(\ref{eq:scale}). Before the logit, $\hat{\mathbf{r}}$ is clipped to $[10^{-4},\,1-10^{-4}]$ and evaluated in single
precision, which keeps it finite under mixed-precision training. Where a lead is predicted to be corrupted, the head leans toward
the estimate rebuilt from the other leads.

\subsection{Training objective}
All variants are trained with a composite loss in the normalized space, with clean target $\mathbf{y}$ and output
$\hat{\mathbf{y}}$:
\begin{equation}
\begin{aligned}
\mathcal{L}=\;&\overline{(\mathbf{y}-\hat{\mathbf{y}})^2}
+0.25\,\overline{(\Delta_t\mathbf{y}-\Delta_t\hat{\mathbf{y}})^2}\\
&+0.15\Big[\overline{(\mu_\ell(\mathbf{y})-\mu_\ell(\hat{\mathbf{y}}))^2}+\overline{(\sigma_\ell(\mathbf{y})-\sigma_\ell(\hat{\mathbf{y}}))^2}\Big]
+0.05\,\overline{\mathbf{z}^2}\\
&+0.25\,\overline{\big(\mathbf{y}-\tfrac1K\textstyle\sum_k\mathbf{y}^{(k)}\big)^2}
+\big(1-\rho(\mathbf{y},\hat{\mathbf{y}})\big)\\
&+0.25\,\mathrm{BCE}(\boldsymbol{\lambda},\mathbf{s}^{lead})+0.25\,\mathrm{BCE}(\boldsymbol{\lambda}^{el},\mathbf{s}^{el}),
\end{aligned}
\label{eq:loss}
\end{equation}
combining reconstruction, morphology (first differences), per-lead mean and amplitude, a small latent penalty, the estimator's
rough reconstruction, Pearson correlation $\rho$, and the two corruption terms. The weights were fixed in advance and are identical
for all variants and noise models; the Base U-Net, which has no corruption heads, omits the two BCE terms. Lead targets exist under
every noise model, whereas electrode targets exist only for records corrupted by the electrode-level simulator. The electrode term
is therefore zero in additive and dipole-level training and, in mixed training, is averaged over the electrode-corrupted records of
each batch only.

\subsection{Ablation variants}
\label{sec:variants}
\begin{figure*}[!tbp]
\centering
\includegraphics[width=0.88\linewidth,height=0.78\textheight,keepaspectratio]{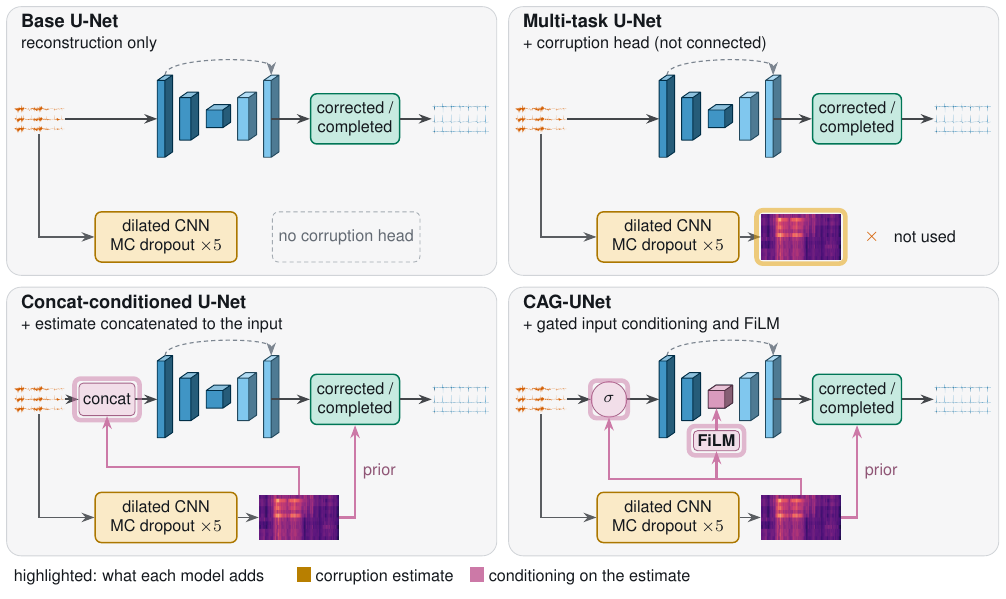}
\caption{Ablation variants. All share the trunk, output head and training protocol and differ in whether a corruption estimate is learned and how it enters the reconstruction: Base U-Net, Multi-task U-Net (separate corruption head, not connected to the trunk), Concat-conditioned U-Net (estimate concatenated to the input) and CAG-UNet (gated input conditioning and FiLM).}
\label{fig:evolution}
\end{figure*}

The corruption estimator is a separate network: it reads the same scaled input as the trunk and shares no weights with it. The
variants differ in whether its output reaches the trunk and, with it, whether the reconstruction loss reaches the estimator. To
isolate each component, four variants share the trunk, output head and training protocol (Fig.~\ref{fig:evolution}): the \textit{Base U-Net}
(trunk and head; the estimator is run and trained on its rough reconstruction, but it has no corruption head and its
uncertainty is unused); the \textit{Multi-task U-Net} (adds the supervised corruption heads, whose output is not connected to the
trunk); the \textit{Concat-conditioned U-Net} (adds
$[\mathbf{U},\hat{\mathbf{r}}]$ concatenated to the trunk input, detached from the reconstruction loss, and the prior of
Eq.~(\ref{eq:head})); and \textit{CAG-UNet}, the proposed model with the gated input conditioning and FiLM of
Eqs.~(\ref{eq:gate})--(\ref{eq:film}) and the same prior. In the Base and Multi-task U-Nets no gradient therefore passes between
estimator and trunk: the two are trained jointly under one optimizer and interact only through the common gradient-norm clipping and
the random-number sequence, so ``Multi-task'' refers to the joint objective, not to a shared encoder. In the Concat-conditioned
U-Net the estimate is detached, so the estimator is still shaped only by its own losses; in CAG-UNet the reconstruction loss also
reaches the estimator through the gated input path and FiLM.

\section{Experimental setup}
\label{sec:setup}

\subsection{Data}
\label{sec:data}
We used PTB-XL v1.0.3 \cite{wagner2020} (21,799 10-s 12-lead ECGs at 500\,Hz) with its official stratified folds. Records
without any noise annotation (baseline drift, static noise, burst noise, electrode problems) formed the clean training set
(folds 1--8; 13,283 records), the clean validation set (fold 9; 1,623) and the clean test set (fold 10; 1,652). Records with
noise annotations formed a real-noise development set (folds 1--9; 4,433), the only real-noise data used for tuning, and a
real-noise test set (fold 10; 517). Records with pacemakers were excluded, and all split manifests were frozen and hashed. Every
signal passed the same device filter (Butterworth band-pass 0.67--75\,Hz, 50\,Hz notch, zero phase), matching the electrocardiograph of the external cohort. Artifacts are simulated on the unfiltered signal, and the filter is
then applied to both the corrupted input and the clean target. It removes much of the simulated artifact power: for the
electrode-level simulator (one clean record, 300 random draws from the validation noise pool, no lead-off or cable reversal unless
stated) the median share of lead-level artifact power that remained was 46\% for electrode motion, 24\% for muscle noise, 4\% for
powerline interference, 2\% for baseline wander, 12\% for the four together and 3\% for lead-off alone. What reaches the network is
the part inside the passband and outside the notch, and the signal-to-noise ratio of Eq.~(\ref{eq:snr}), set before filtering,
understates that of the filtered input. NSTDB noise was split by time (70/15/15\% for training, validation and test), so test
noise was never seen in training.

\subsection{Noise models}
Four training noise models share the severity table of Section~\ref{sec:sim}. \textit{Additive:} NSTDB baseline wander added to
all leads, muscle and electrode-motion noise added to a limb or chest lead group or to all leads, plus zero-filled dropout windows
(probability 0.2), following the convention of the denoising literature. \textit{Dipole-level:} the same NSTDB noise generated on
the three vectorcardiographic axes and projected with the inverse Dower transform \cite{sameni2007,edenbrandt1988}.
\textit{Electrode-level:} the simulator of Section~\ref{sec:sim}. \textit{Mixed:} each training record is corrupted by one of the
three pure models. Test noise was generated with fixed seeds, so that every model was evaluated on identical noise realizations.

\subsection{Baselines}
Two baselines were retrained from scratch under the identical protocol (same data, noise, filter, scaling, stopping rule and
checkpoint rule): a multi-lead 1-D U-Net with the same trunk (12 leads in and out, 517,292 parameters, mean squared error loss), a
standard multi-lead denoiser with full multi-lead context but no corruption awareness, and CBAM-DAE \cite{chorney2023} (216,804
parameters, per-lead 512-sample windows), a single-lead attention autoencoder published in Biomedical Signal Processing and
Control. The strict architectural control for the corruption-aware conditioning is the Base U-Net of
Section~\ref{sec:variants}: it has the same trunk and output head and the same loss apart from the two corruption terms, and it
uses no corruption estimate. Recent diffusion denoisers \cite{li2024descod,li2026tfcdiff} were not retrained
(Section~\ref{sec:limits}). Single-lead denoisers cannot use the Einthoven and Wilson-terminal relations between leads (CBAM-DAE
violates them, Section~\ref{sec:realnoise}), so the controlled comparisons of this study rest on the multi-lead models.

\subsection{Implementation details}
All models were implemented in PyTorch and trained with AdamW (learning rate $10^{-3}$, weight decay $10^{-4}$, batch size 8,
linear warm-up over 200 steps, gradient clipping at norm 1.0, mixed precision), with fresh noise drawn for every record in every
epoch. The learning rate was halved after three consecutive epochs without a validation-RMSE improvement of more than 0.2\%,
training stopped after five such epochs (at most 40 epochs), and a 10-epoch cosine-annealing tail followed; the checkpoint with the
lowest validation RMSE was kept. CAG-UNet, the Base U-Net and the U-Net on electrode-level noise and the U-Net on additive noise
were trained with three seeds, the remaining models with one; seeds 1 and 2 of the Multi-task and Concat-conditioned U-Nets were
trained after the test evaluation. Backbone and width were selected on validation data before any test evaluation. Training used
NVIDIA T4 GPUs. Parts of the code were written with the assistance of Claude (Anthropic) and were reviewed by the authors and
checked by unit tests.

\subsection{Evaluation metrics}
\textit{Simulated noise.} The primary metric is the per-record RMSE over all samples and leads, averaged over the $N$ records and
over seeds,
\begin{equation}
\mathrm{RMSE}_r=\sqrt{\frac{1}{12T}\sum_{\ell=1}^{12}\sum_{t=1}^{T}\big(\hat x_{t,\ell}-x_{t,\ell}\big)^2}.
\label{eq:rmse}
\end{equation}
For comparability with the literature \cite{romero2021,li2024descod} we also report, per lead and averaged over the leads, the
output SNR, the sum of squared differences (SSD), the maximum absolute difference (MAD), the percent RMS difference (PRD), cosine
similarity and Pearson correlation, as well as the pooled RMSE over all records.

\textit{Real noise.} Without a clean reference, real-noise removal was measured by the beat residual ratio,
\begin{equation}
\rho_{\mathrm{BR}}=\frac{\mathrm{BR}(\hat{\mathbf{x}})}{\mathrm{BR}(\tilde{\mathbf{x}})},\qquad
\mathrm{BR}(\mathbf{v})=\sqrt{\overline{\big(\mathbf{v}-\mathrm{template}(\mathbf{v})\big)^2}},
\label{eq:br}
\end{equation}
where $\mathrm{template}(\mathbf{v})$ is the record's median beat: beats are detected on the QRS-band energy of the eight
independent leads, each inter-beat segment is resampled to a common length, the sample-wise median over segments is taken, and the
median beat is mapped back onto every segment. $\rho_{\mathrm{BR}}<1$ means that beat-to-beat noise was removed. Physical
consistency was measured by the lead-consistency residual (mean RMS violation of the Einthoven and Goldberger relations), and
morphology preservation by the median QRS amplitude kept.

\textit{Corruption output.} The time-averaged lead corruption $\bar r_\ell$ was compared with the technicians' noisy-lead annotations
by the within-record AUROC, averaged over the records $\mathcal{R}$ that have both annotated ($P_r$) and unannotated ($N_r$) leads:
\begin{equation}
\begin{aligned}
\mathrm{AUROC}_{\mathrm{within}}={}&\frac{1}{|\mathcal{R}|}\sum_{r\in\mathcal{R}}\frac{1}{|P_r||N_r|}\sum_{p\in P_r}\sum_{n\in N_r}\\
&\Big(\mathbf{1}[\bar r_p>\bar r_n]+\tfrac12\mathbf{1}[\bar r_p=\bar r_n]\Big).
\end{aligned}
\label{eq:auroc}
\end{equation}

\textit{Diagnostic information.} A frozen classifier trained with the unmodified PTB-XL benchmark recipe (resnet1d\_wang, 100\,Hz)
\cite{strodthoff2021} on the clean training set reached a clean-validation macro AUROC of 0.927 (published benchmark 0.930). Its
macro AUROC over the five diagnostic superclasses was compared on noisy, reconstructed and clean signals.

\textit{Intervals.} PR, QRS and QT on lead II were measured with a wavelet delineator \cite{martinez2004,makowski2021} and a
median-beat delineator, against the clean signal's own intervals and against the GE 12SL values of PTB-XL+ \cite{strodthoff2023},
with the IEC 60601-2-25 tolerances \cite{iec2011} as reference.

\subsection{Hypotheses and statistical analysis}
\label{sec:stats}
Four hypotheses were fixed before the test evaluation. H1a/H1b: CAG-UNet has a lower per-record RMSE than the Base U-Net and the
U-Net on electrode-level noise. H2a/H2b: electrode-level training lowers the real-noise beat residual ratio relative to additive
training for the U-Net and for CBAM-DAE (H2c, dipole-level training, estimation only). H3: the within-record AUROC of CAG-UNet's
corruption output exceeds 0.5. H4a: CAG-UNet raises the classifier's macro AUROC over the noisy input under electrode-level noise
(H4b real noise, and H4c-i and H4c-ii comparisons with the Base U-Net and the U-Net, estimation only). Intervals were obtained by paired bootstrap
over records \cite{efron1993} (2,000 resamples, 95\% percentile intervals; 1,000 resamples for the classifier), with Holm correction
\cite{holm1979} within $\{$H1a, H1b$\}$ and $\{$H2a, H2b$\}$ at a one-sided $\alpha=0.025$, and Wilcoxon signed-rank tests
\cite{wilcoxon1945} as a check. The minimum detectable effect at 80\% power,
$\mathrm{MDE}=2.8016\,\mathrm{SD}(d)/\sqrt{n}$, was computed post hoc for the paired real-noise comparisons. The analysis plan was written after the validation results had been read and approved before the test splits were evaluated; it
was not deposited in a public registry. The test notebook ran only on an approved plan and recorded the SHA-256 hashes of the plan
and of all 24 checkpoints in a manifest. One deviation is disclosed: the per-record RMSE replaced the
pooled RMSE as the tested primary metric after validation showed that the worst 5\% of records dominated the pooled error; the
pooled result is reported as well. Analyses added after the test are labeled post hoc.

\subsection{External cohort of photographed paper ECGs}
As an exploratory check outside the simulated mechanism, where signal errors arise from camera capture and trace digitization rather
than skin--electrode physics, we collected an external cohort of smartphone photographs of
printed 12-lead ECG reports at a hospital in Sylhet, Bangladesh, between 1 July and 27 August 2026. Of 398 photographs one was a byte-identical copy, leaving 397 sheets from two devices: 218 GE MAC (3$\times$4 layout,
2.5\,s per lead, plus a 10-s rhythm strip) and 179 EDAN SE-12 (12$\times$1 layout, 10\,s per lead). Sixty-six sheets were photographs of 28 repeated printouts; every analysis counts one photograph per printout, and the SE-12 analyses exclude the two sheets used to tune the SE-12
digitizer. Whether different printouts come from different patients cannot be established after de-identification; header numbers
read automatically from 329 of the 397 sheets matched only between photographs of the same printout. Each photograph was perspective-corrected and
cropped; the patient header, clinic names, doctors' stamps and handwriting were masked after review of every image. GE sheets were
digitized with Open-ECG-Digitizer \cite{stenhede2026}. SE-12 sheets were digitized with a method of our own built on its trace segmentation (\ref{app:digitization}). A sheet
was usable when at least 90\% of the printed signal was recovered and the Einthoven correlation (lead II against I + III) was at
least 0.7. The devices' printed measurements and interpretation statements were read from crops of the printed blocks and checked
for consistency with Bazett's formula \cite{bazett1920} (all 187 checkable sheets within 5\,ms); statements were mapped to the five
PTB-XL diagnostic superclasses by fixed rules. Both were read from the crops and verified against the image of every sheet. Analyses on this cohort were decided after the confirmatory test and are
exploratory: heart rate and intervals from the digitized rhythm strip against the printed values (Bland--Altman \cite{bland1986},
ICC(A,1) \cite{shrout1979}); classification of GE sheets with a classifier trained on PTB-XL assembled the way GE prints it, in a
plain and a digitization-robust version whose training-time distortions were declared before training (each tested once); and
photograph-to-diagnosis pipelines for SE-12 sheets with and without denoising. The digitization-robust classifiers were trained on
PTB-XL with random distortions that imitate the digitized traces (\ref{app:digitization}).

\section{Results}
\label{sec:results}

\subsection{Reconstruction of electrode-level artifacts}
\begin{figure*}[!tbp]
\centering
\includegraphics[width=1.0\linewidth,height=0.78\textheight,keepaspectratio]{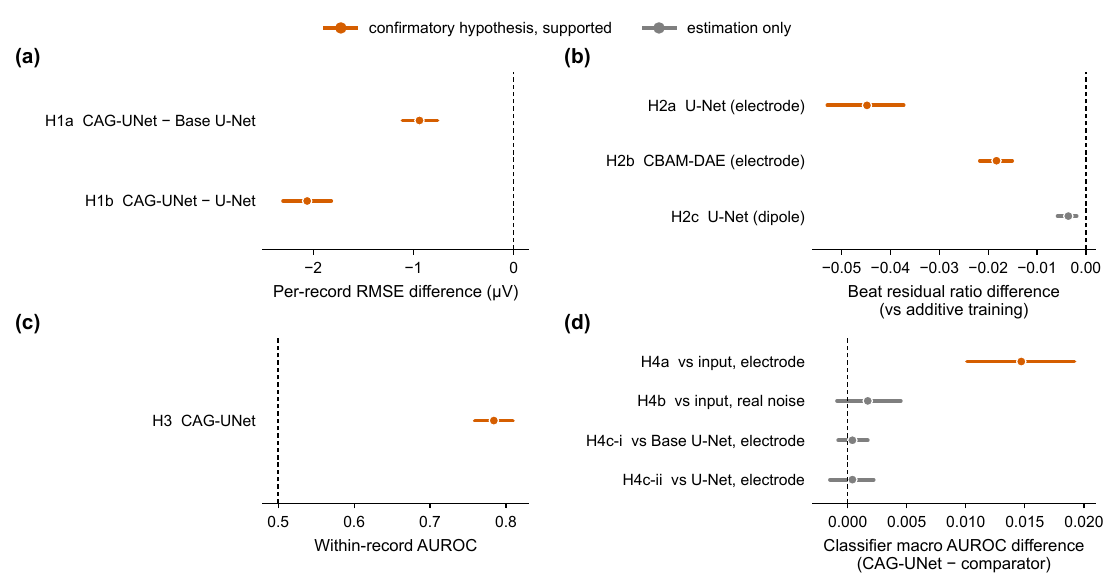}
\caption{Results of the single test evaluation (estimates with 95\% bootstrap intervals). (a) H1a, H1b: per-record RMSE on electrode-level noise. (b) H2a--H2c: real-noise beat residual ratio of the training noise in parentheses minus additive training. (c) H3: within-record AUROC of the corruption output. (d) H4: classifier macro AUROC. Orange: confirmatory hypothesis, supported; gray: estimation only. Dashed lines: no difference ((c): chance).}
\label{fig:confirm}
\end{figure*}

\begin{figure*}[!tbp]
\centering
\includegraphics[width=1.0\linewidth,height=0.78\textheight,keepaspectratio]{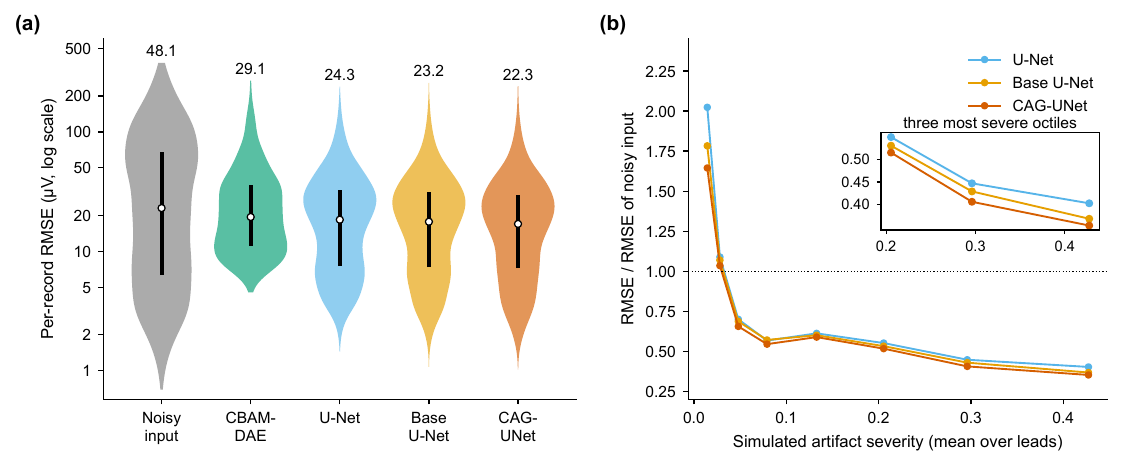}
\caption{Electrode-level test noise. (a) Distribution of the per-record RMSE (logarithmic scale; bar: interquartile range; dot: median; number: mean in $\mu$V). (b) Mean per-record RMSE relative to the noisy input by severity octile of the record; inset: the three most severe octiles.}
\label{fig:detail}
\end{figure*}

\begin{figure*}[!tbp]
\centering
\includegraphics[width=1.0\linewidth,height=0.78\textheight,keepaspectratio]{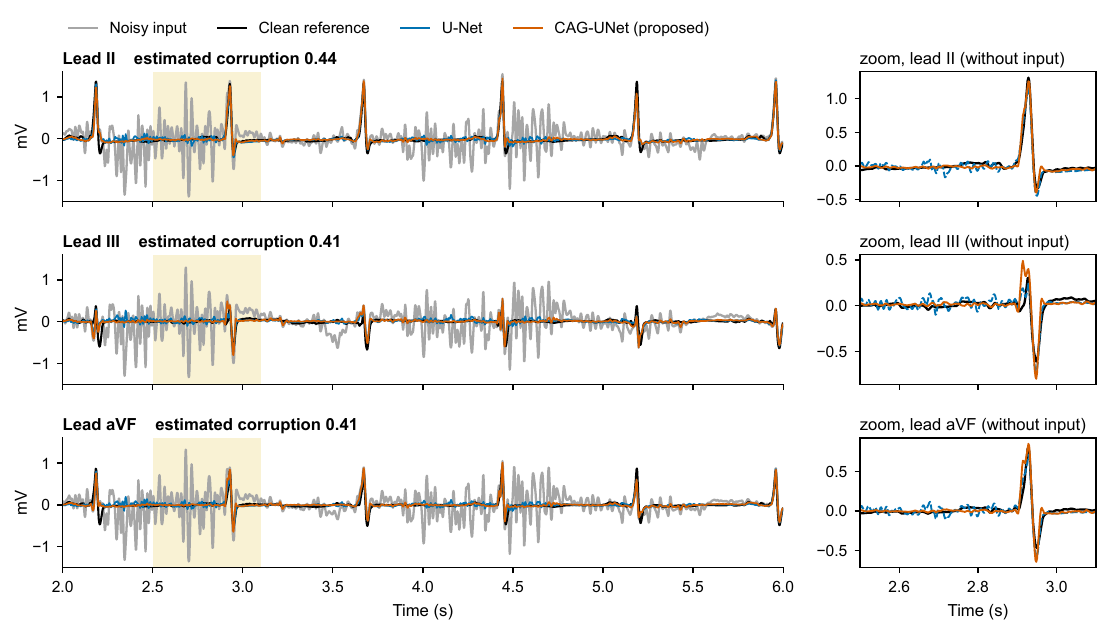}
\caption{PTB-XL test record 11616, the record closest to the 90th percentile of input severity, on electrode-level noise (its three most corrupted leads, 2--6\,s): noisy input, clean reference and the outputs of the U-Net (blue; dashed in the zoom) and CAG-UNet, with CAG-UNet's estimated corruption of each lead. Right: the shaded interval without the input. Over the whole record (all leads, seed 0) the RMSE is 43.4\,$\mu$V for CAG-UNet and 46.0\,$\mu$V for the U-Net; neither model is closer in every lead and beat.}
\label{fig:example}
\end{figure*}

Table~\ref{tab:metrics} lists the standard metrics on electrode-level test noise. CAG-UNet achieved the best value of every
metric: per-record RMSE 22.3\,$\mu$V against 23.2 (Base U-Net), 24.3 (U-Net) and 29.1\,$\mu$V (CBAM-DAE), from 48.1\,$\mu$V at the
input, with SNR 20.78\,dB, PRD 15.3\% and cosine similarity 0.975. Both confirmatory comparisons were supported
(Table~\ref{tab:hyp}, Fig.~\ref{fig:confirm}): CAG-UNet $-$ Base U-Net $-$0.94\,$\mu$V (95\% CI $-$1.11 to $-$0.76; ratio 0.959;
Wilcoxon $p<10^{-100}$) and CAG-UNet $-$ U-Net $-$2.06\,$\mu$V ($-$2.30 to $-$1.82; ratio 0.915; $p<10^{-100}$). The
originally planned pooled RMSE pointed the same way (CAG-UNet/Base U-Net 0.968, 0.954--0.986; CAG-UNet/U-Net 0.922,
0.903--0.944). The advantage over the U-Net held in every seed, every severity octile, every lead and every diagnostic superclass,
and grew to 12.5\% in the most severe octile (49.1 against 56.1\,$\mu$V; Fig.~\ref{fig:detail}b). The advantage over the Base
U-Net was of the size of seed-to-seed variation and almost vanished in seed 2 ($-$0.20\,$\mu$V, $-$0.41 to 0.01). At the lowest
severities every model added more error than the input contained, CAG-UNet the least (4.2 against an input of 2.6\,$\mu$V in the
mildest octile). Fig.~\ref{fig:example} shows a record at the 90th percentile of input error.

\begin{table*}[!tbp]
\centering
\footnotesize
\setlength{\tabcolsep}{4pt}
\caption{Standard denoising metrics on electrode-level test noise (1,652 clean test records; mean $\pm$ SD over records; seed-averaged where several seeds exist). Best values in bold.}
\label{tab:metrics}
\begin{adjustbox}{max width=\linewidth}
\begin{tabular}{lllllllllll}
\toprule
Model & Training noise & Seeds & RMSE ($\mu$V) & SNR (dB) & SSD (mV$^2$) & MAD (mV) & PRD (\%) & Cosine & Pearson \\ \midrule
Noisy input & -- & -- & 48.1 $\pm$ 59.7 & 19.34 $\pm$ 11.17 & 29.34 $\pm$ 70.01 & 0.227 $\pm$ 0.287 & 31.6 $\pm$ 42.8 & 0.921 $\pm$ 0.133 & 0.921 $\pm$ 0.133 \\
CAG-UNet (proposed) & electrode & 3 & \textbf{22.3 $\pm$ 21.8} & \textbf{20.78 $\pm$ 7.64} & \textbf{4.87 $\pm$ 14.06} & \textbf{0.137 $\pm$ 0.144} & \textbf{15.3 $\pm$ 12.1} & \textbf{0.975 $\pm$ 0.050} & \textbf{0.975 $\pm$ 0.050} \\
Concat-conditioned U-Net & electrode & 3 & 23.0 $\pm$ 21.9 & 20.47 $\pm$ 7.48 & 5.06 $\pm$ 13.63 & 0.144 $\pm$ 0.149 & 15.8 $\pm$ 12.5 & 0.973 $\pm$ 0.051 & 0.974 $\pm$ 0.051 \\
Multi-task U-Net & electrode & 3 & 23.5 $\pm$ 22.5 & 20.37 $\pm$ 7.60 & 5.34 $\pm$ 14.22 & 0.143 $\pm$ 0.150 & 16.1 $\pm$ 12.9 & 0.972 $\pm$ 0.053 & 0.973 $\pm$ 0.053 \\
Base U-Net & electrode & 3 & 23.2 $\pm$ 22.3 & 20.37 $\pm$ 7.52 & 5.19 $\pm$ 14.24 & 0.142 $\pm$ 0.147 & 15.9 $\pm$ 12.6 & 0.973 $\pm$ 0.052 & 0.974 $\pm$ 0.051 \\
U-Net & electrode & 3 & 24.3 $\pm$ 23.4 & 19.71 $\pm$ 7.43 & 5.73 $\pm$ 14.76 & 0.142 $\pm$ 0.147 & 16.9 $\pm$ 13.9 & 0.971 $\pm$ 0.055 & 0.971 $\pm$ 0.054 \\
CBAM-DAE & electrode & 1 & 29.1 $\pm$ 29.1 & 18.36 $\pm$ 5.56 & 8.48 $\pm$ 23.52 & 0.164 $\pm$ 0.152 & 18.8 $\pm$ 15.5 & 0.955 $\pm$ 0.106 & 0.955 $\pm$ 0.105 \\
CAG-UNet & mixed & 1 & 23.7 $\pm$ 24.4 & 20.51 $\pm$ 7.91 & 5.78 $\pm$ 18.97 & 0.149 $\pm$ 0.158 & 16.1 $\pm$ 12.9 & 0.972 $\pm$ 0.055 & 0.972 $\pm$ 0.055 \\
CAG-UNet & additive & 1 & 47.3 $\pm$ 58.7 & 18.93 $\pm$ 10.43 & 28.44 $\pm$ 68.58 & 0.226 $\pm$ 0.284 & 31.2 $\pm$ 42.2 & 0.922 $\pm$ 0.131 & 0.922 $\pm$ 0.131 \\
U-Net & additive & 3 & 47.3 $\pm$ 58.7 & 18.98 $\pm$ 10.43 & 28.42 $\pm$ 68.49 & 0.225 $\pm$ 0.283 & 31.1 $\pm$ 42.2 & 0.922 $\pm$ 0.131 & 0.922 $\pm$ 0.131 \\
\bottomrule
\end{tabular}
\end{adjustbox}
\end{table*}

\begin{table*}[!tbp]
\centering
\footnotesize
\setlength{\tabcolsep}{4pt}
\caption{Pre-specified hypotheses (single test evaluation; paired bootstrap over records; Holm correction within $\{$H1a, H1b$\}$ and $\{$H2a, H2b$\}$).}
\label{tab:hyp}
\begin{adjustbox}{max width=\linewidth}
\begin{tabular}{lllll}
\toprule
Hypothesis & Comparison & Values & Difference [95\% CI] & Result \\ \midrule
H1a & CAG-UNet $-$ Base U-Net, per-record RMSE, electrode noise & 22.3 vs 23.2\,$\mu$V & $-$0.94\,$\mu$V [$-$1.11, $-$0.76] & supported \\
H1b & CAG-UNet $-$ U-Net, per-record RMSE, electrode noise & 22.3 vs 24.3\,$\mu$V & $-$2.06\,$\mu$V [$-$2.30, $-$1.82] & supported \\
H2a & U-Net, electrode $-$ additive training, beat residual ratio (real) & 0.9527 vs 0.9975 & $-$0.0448 [$-$0.0529, $-$0.0373] & supported \\
H2b & CBAM-DAE, electrode $-$ additive training (real) & 0.9424 vs 0.9607 & $-$0.0183 [$-$0.0217, $-$0.0151] & supported \\
H2c & U-Net, dipole $-$ additive training (real) & 0.9939 vs 0.9975 & $-$0.0036 [$-$0.0058, $-$0.0019] & estimation \\
H3 & CAG-UNet within-record AUROC of the corruption output (402 records) & 0.784 & [0.759, 0.809] vs 0.5 & supported \\
H4a & CAG-UNet $-$ noisy input, classifier macro AUROC, electrode noise & 0.9208 vs 0.9061 & +0.0147 [0.0101, 0.0192] & supported \\
H4b & CAG-UNet $-$ noisy input, real noise & 0.9166 vs 0.9148 & +0.0017 [$-$0.0009, 0.0045] & estimation \\
H4c-i & CAG-UNet $-$ Base U-Net, classifier macro AUROC, electrode noise & 0.9208 vs 0.9203 & +0.0004 [$-$0.0008, 0.0017] & estimation \\
H4c-ii & CAG-UNet $-$ U-Net, classifier macro AUROC, electrode noise & 0.9208 vs 0.9204 & +0.0004 [$-$0.0015, 0.0022] & estimation \\
\bottomrule
\end{tabular}
\end{adjustbox}
\end{table*}

\subsection{Denoisers remove almost only the noise they were trained on}
\begin{figure*}[!tbp]
\centering
\includegraphics[width=1.0\linewidth,height=0.78\textheight,keepaspectratio]{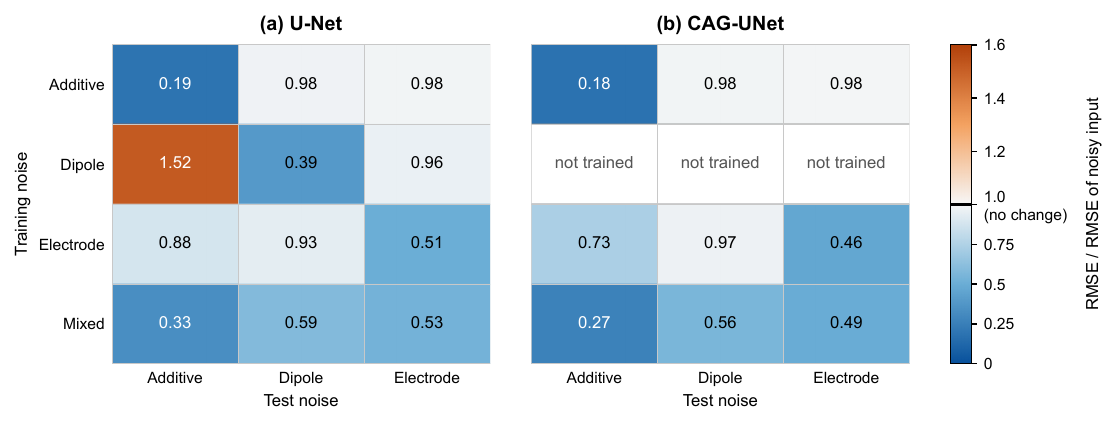}
\caption{Cross-noise generalization: mean per-record RMSE divided by that of the noisy input, for each training noise (rows) and test noise (columns). (a) U-Net. (b) CAG-UNet. Values below 1 (blue) mean that noise was removed and values above 1 (orange) that the output is worse than the input. CAG-UNet has no dipole-level model under the final training protocol; the analysis plan, fixed before testing, reported such cells only where a trained model existed.}
\label{fig:cross}
\end{figure*}

Fig.~\ref{fig:cross} gives the per-record RMSE relative to the noisy input for every pair of training and test noise. Each model
removed most of the noise it was trained on (U-Net: ratio 0.19 on additive, 0.39 on dipole-level and 0.51 on electrode-level noise;
CAG-UNet: 0.18 and 0.46) and almost none of the other types (0.88--0.98). The dipole-trained U-Net made additive-noise records
worse than no denoising (ratio 1.52). Mixed training transferred best (U-Net 0.33/0.59/0.53 and CAG-UNet 0.27/0.56/0.49 for
additive/dipole-level/electrode-level test noise).

\subsection{Electrode-level training transfers to real noise}
\label{sec:realnoise}
On the 517 real noisy test recordings (Tables~\ref{tab:hyp} and~\ref{tab:real}), electrode-level training reduced the beat residual
ratio more than additive training in both architectures: U-Net $-$0.0448 ($-$0.0529 to $-$0.0373) and CBAM-DAE $-$0.0183
($-$0.0217 to $-$0.0151), both significant after Holm correction (H2a, H2b). Dipole-level training gave a much smaller gain
($-$0.0036, $-$0.0058 to $-$0.0019; H2c), although its noise was as realistic as the electrode-level noise by summary statistics. The
minimum detectable paired effects at 80\% power were 0.012 and 0.005, about a quarter of the observed effects. The absolute changes
were small: the median beat residual ratio of the electrode-trained models was 0.986 (U-Net), 0.964 (CBAM-DAE) and 0.990
(CAG-UNet). The single-lead CBAM-DAE violated the lead relations under every training noise (median residual 5.6--7.2\,$\mu$V
against 0.28\,$\mu$V for the input), whereas the electrode-trained multi-lead U-Net kept them (0.29\,$\mu$V).

\begin{table*}[!tbp]
\centering
\small
\setlength{\tabcolsep}{4pt}
\caption{Real noise (517 real-noise test records): medians over records, seed-averaged per record.}
\label{tab:real}
\begin{adjustbox}{max width=\linewidth}
\begin{tabular}{llccc}
\toprule
Model & Training noise & Lead consistency ($\mu$V) & Beat residual ratio & QRS amplitude kept \\ \midrule
Noisy input & -- & 0.28 & 1.000 & 1.000 \\
CAG-UNet (proposed) & electrode & 0.90 & 0.990 & 0.999 \\
Concat-conditioned U-Net & electrode & 1.18 & 0.988 & 0.999 \\
Multi-task U-Net & electrode & 1.09 & 0.988 & 0.998 \\
Base U-Net & electrode & 1.01 & 0.988 & 0.998 \\
U-Net & electrode & 0.29 & 0.986 & 0.998 \\
U-Net & dipole & 0.28 & 0.997 & 1.000 \\
U-Net & additive & 0.78 & 0.999 & 1.000 \\
CBAM-DAE & electrode & 7.18 & 0.964 & 0.970 \\
CBAM-DAE & additive & 6.06 & 0.973 & 0.981 \\
CAG-UNet & additive & 0.59 & 0.998 & 1.000 \\
\bottomrule
\end{tabular}
\end{adjustbox}
\end{table*}

\subsection{Ablation studies}
\label{sec:ablation}
\begin{figure}[!htbp]
\centering
\includegraphics[width=0.9\linewidth,height=0.78\textheight,keepaspectratio]{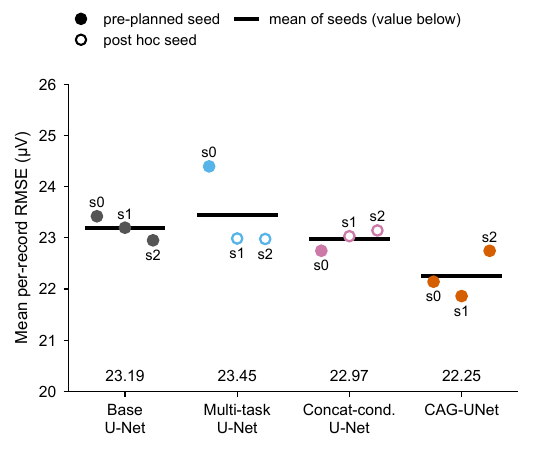}
\caption{Ablation of the model components on electrode-level test noise. Points: seeds 0--2 (open: trained post hoc); horizontal lines and the values below: mean over seeds. The vertical axis does not start at zero.}
\label{fig:ladder}
\end{figure}

\textit{Model components.} Table~\ref{tab:ladder} and Fig.~\ref{fig:ladder} give the ablation with three seeds of every variant,
evaluated on identical test noise; seeds 1 and 2 of the Multi-task and Concat-conditioned U-Nets were trained after the test
evaluation. Adding the unconnected corruption heads did not help ($+$0.26\,$\mu$V against the Base U-Net, 1.1\% worse; $+$0.98, $-$0.21 and
$+$0.03\,$\mu$V in seeds 0--2); because the trunk receives no gradient from these heads, this difference reflects training
variability, which the record-level interval does not include, rather than an effect of an auxiliary task on the trunk.
Concatenating the estimate helped little and not in every seed ($-$0.22\,$\mu$V, 0.9\% better; $+$0.19\,$\mu$V in seed 2). Gated conditioning with FiLM improved
on concatenation in every seed, by 0.40--1.17\,$\mu$V ($-$0.72\,$\mu$V on average, $-$0.83 to $-$0.60; 3.2\%). The benefit therefore comes from how the estimate conditions the network rather than from merely computing or providing it.
CAG-UNet differs from the Concat-conditioned U-Net in two linked respects, the gated and modulated conditioning and the
reconstruction gradient that reaches the estimator through it, and this ablation does not separate them.

\textit{Simulator components.} In a single-seed analysis added after the test evaluation, the U-Net was retrained without one
simulator component at a time. Every removal weakened real-noise removal (Table~\ref{tab:components}): removing lead-off raised the beat residual ratio by 0.0203
(0.0145--0.0269), WCT propagation by 0.0074, inter-electrode coupling by 0.0065 and powerline by 0.0055 (all intervals excluding
zero), against 0.0485 for additive training. Lead-off and WCT propagation, the two mechanisms an additive model cannot produce,
carry most of the benefit, and every ablated electrode-level simulator remained far better than additive training.

\begin{table*}[!tbp]
\centering
\small
\setlength{\tabcolsep}{4pt}
\caption{Ablation of the model components on electrode-level test noise: mean per-record RMSE ($\mu$V) per seed and paired differences of the seed-averaged records (bootstrap, 2,000 resamples). Seeds 1--2 of the Multi-task and Concat-conditioned U-Nets were trained post hoc.}
\label{tab:ladder}
\begin{adjustbox}{max width=\linewidth}
\begin{tabular}{lcccclc}
\toprule
Variant & Seed 0 & Seed 1 & Seed 2 & Mean & Compared with & Difference [95\% CI] \\ \midrule
Base U-Net & 23.42 & 23.20 & 22.95 & 23.19 & -- & -- \\
Multi-task U-Net & 24.40 & 22.99 & 22.98 & 23.45 & vs Base U-Net & +0.26 [+0.12, +0.40] \\
Concat-conditioned U-Net & 22.75 & 23.03 & 23.14 & 22.97 & vs Base U-Net & $-$0.22 [$-$0.37, $-$0.05] \\
CAG-UNet & 22.14 & 21.86 & 22.75 & 22.25 & vs Concat-conditioned & $-$0.72 [$-$0.83, $-$0.60] \\
\bottomrule
\end{tabular}
\end{adjustbox}
\end{table*}

\begin{table*}[!tbp]
\centering
\small
\setlength{\tabcolsep}{4pt}
\caption{Simulator component ablation (post hoc; U-Net, seed 0). Simulated: mean per-record RMSE on full electrode-level test noise (input 48.07\,$\mu$V). Real: mean beat residual ratio on the real-noise test set and paired difference to the full simulator.}
\label{tab:components}
\begin{adjustbox}{max width=\linewidth}
\begin{tabular}{lccc}
\toprule
Training noise & Simulated RMSE ($\mu$V) & Real beat residual ratio & Difference to full [95\% CI] \\ \midrule
Full electrode-level simulator & 24.00 & 0.9489 & reference \\
Without inter-electrode coupling & 24.59 & 0.9554 & +0.0065 [0.0040, 0.0091] \\
Without powerline & 24.34 & 0.9544 & +0.0055 [0.0032, 0.0081] \\
Without WCT propagation & 26.58 & 0.9563 & +0.0074 [0.0049, 0.0098] \\
Without lead-off & 33.33 & 0.9693 & +0.0203 [0.0145, 0.0269] \\
Additive training (reference) & 47.15 & 0.9974 & +0.0485 \\
\bottomrule
\end{tabular}
\end{adjustbox}
\end{table*}

\subsection{The corruption output locates noisy leads}
\begin{figure*}[!tbp]
\centering
\includegraphics[width=1.0\linewidth,height=0.78\textheight,keepaspectratio]{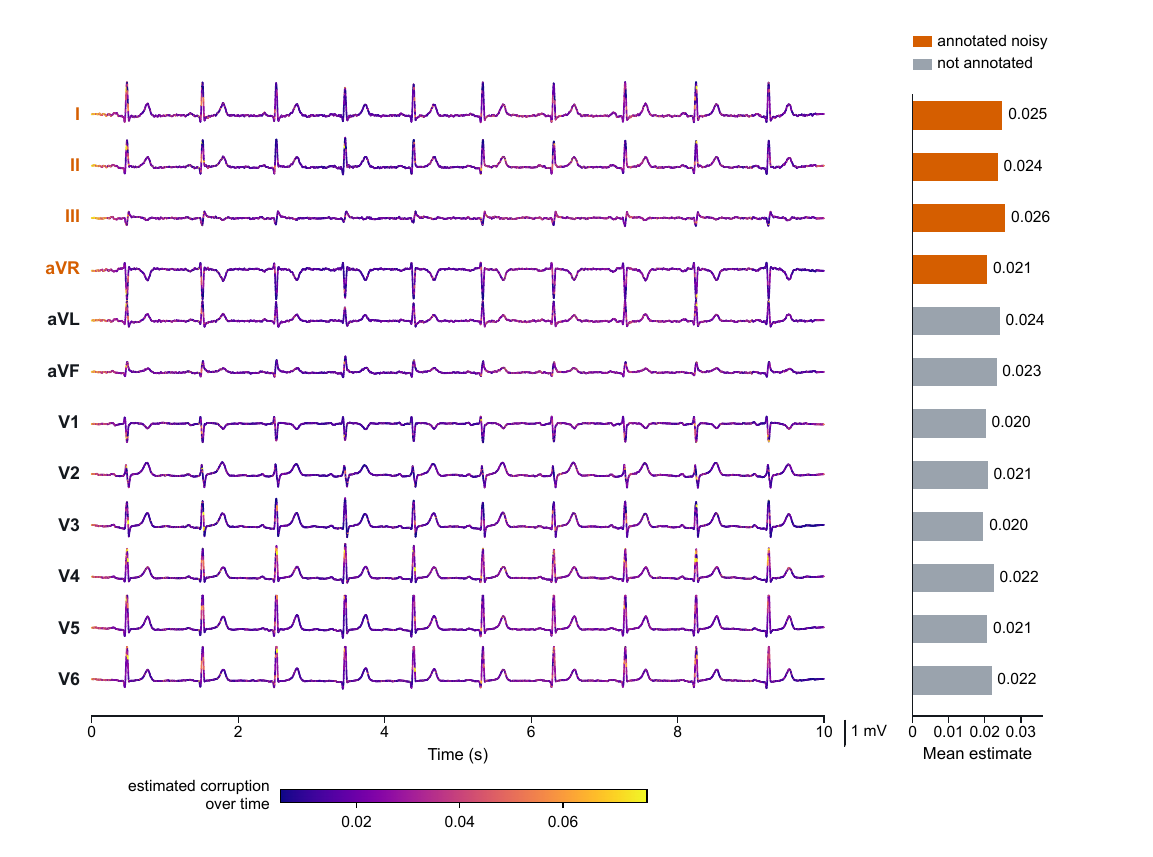}
\caption{CAG-UNet's corruption estimate on real noisy PTB-XL test record 17420, whose technicians annotated leads I, II, III and aVR as noisy; the record was chosen by a fixed rule (median input beat residual among records with 2--6 annotated leads). Color: estimated corruption over time, scaled to this record's range; bars: mean per lead. The estimates are low throughout, with local maxima at some QRS complexes; the within-record AUROC is 0.78 (all records: 0.784). No real-noise label was used in training.}
\label{fig:realmap}
\end{figure*}

Within the 402 real records that had both annotated noisy and clean leads, CAG-UNet's lead corruption output ranked the noisy leads
higher with an AUROC of 0.784 (0.759--0.809; H3 supported; Fig.~\ref{fig:realmap}); pooled across records the AUROC was 0.624. Only
electrode-level training taught this: trained on mixed noise CAG-UNet reached 0.532, and trained on additive noise 0.355, pointing
away from the annotated leads. On simulated electrode noise the output was well calibrated against the true lead severity
(Spearman 0.87 over 19,824 record-leads; expected calibration error 0.016) and against the true electrode severity (Spearman 0.76),
and it was actionable: keeping the 80\% of leads it trusted most lowered their mean reconstruction error from 20.3 to 15.0\,$\mu$V,
close to an oracle that knows the true severity (14.0\,$\mu$V) and far below a random 80\% (20.4\,$\mu$V). In a secondary analysis after the test, the Multi-task and
Concat-conditioned U-Nets, whose corruption heads are not shaped by the reconstruction loss, located real noise slightly better
(0.824 and 0.821; paired differences to CAG-UNet $+$0.040, 0.025--0.056, and $+$0.037, 0.021--0.053). In the 27 PTB-XL records whose
technicians named the leads affected by an electrode problem, CAG-UNet's top-ranked lead was an annotated one in 9, a qualitative
check also made after the test.

\subsection{Diagnostic information and intervals}
Under simulated electrode noise, CAG-UNet restored diagnostic information (Table~\ref{tab:clf}): the frozen classifier's macro AUROC
rose by 0.0147 (0.0101--0.0192) over the noisy input, 77\% of the gap to the clean signal (H4a supported). On real noise the change
was 0.0017 ($-$0.0009 to 0.0045; H4b), and CAG-UNet did not differ from the Base U-Net ($+$0.0004; H4c-i) or the U-Net ($+$0.0004; H4c-ii).
No signal, noisy or reconstructed, met the IEC 60601-2-25 interval tolerances overall; the interval analysis, added
after the test, is given in \ref{app:intervals}.

\begin{table*}[!tbp]
\centering
\small
\setlength{\tabcolsep}{4pt}
\caption{Frozen benchmark classifier on clean, noisy and reconstructed signals (macro AUROC; 1,644 labeled clean test records and 512 labeled real-noise test records; seed-averaged; paired bootstrap, 1,000 resamples).}
\label{tab:clf}
\begin{adjustbox}{max width=\linewidth}
\begin{tabular}{lll}
\toprule
Signal & Electrode-level test noise & Real noise \\ \midrule
Clean (ceiling) & 0.9251 & -- \\
Noisy input (floor) & 0.9061 & 0.9148 \\
CAG-UNet, electrode-trained & 0.9208 (+0.0147 [0.0101, 0.0192]) & 0.9166 (+0.0017 [$-$0.0009, 0.0045]) \\
Base U-Net, electrode-trained & 0.9203 (+0.0142) & 0.9161 (+0.0013) \\
U-Net, electrode-trained & 0.9204 (+0.0143) & 0.9167 (+0.0018) \\
CBAM-DAE, electrode-trained & 0.9121 (+0.0059) & 0.9151 (+0.0003) \\
CAG-UNet, additive-trained & 0.9069 (+0.0008) & 0.9151 (+0.0003) \\
\bottomrule
\end{tabular}
\end{adjustbox}
\end{table*}

\subsection{External cohort of photographed paper ECGs}
\begin{figure*}[!tbp]
\centering
\includegraphics[width=1.0\linewidth,height=0.78\textheight,keepaspectratio]{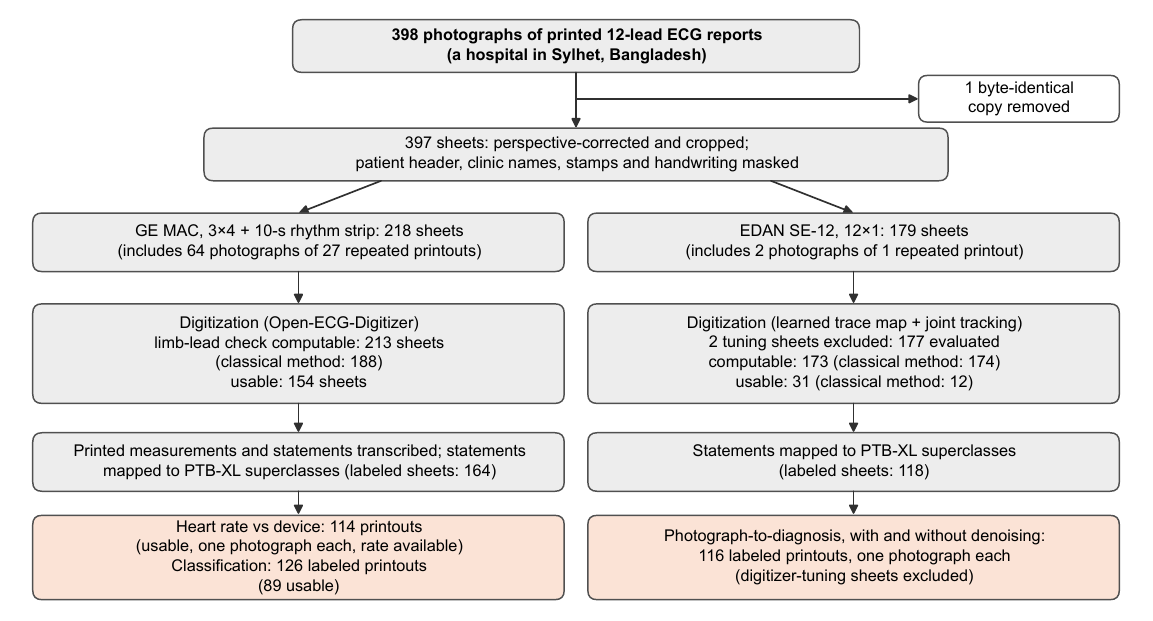}
\caption{External cohort of photographed paper ECGs: flow from raw photographs to analyses. A sheet is usable when at least 90\% of the printed signal is recovered and the Einthoven correlation (lead II against I + III) is at least 0.7.}
\label{fig:cohort}
\end{figure*}

\begin{figure*}[!tbp]
\centering
\includegraphics[width=1.0\linewidth,height=0.78\textheight,keepaspectratio]{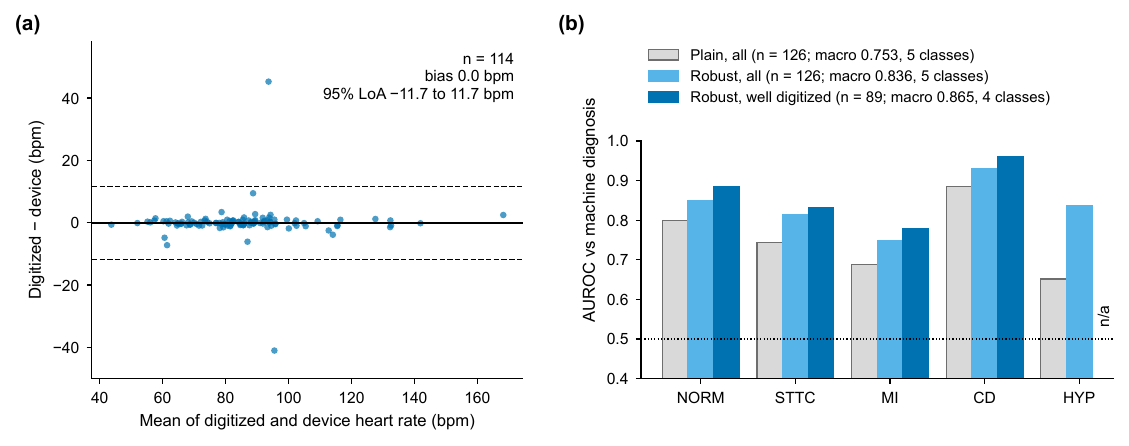}
\caption{External validation on the photographed paper ECGs (exploratory). (a) Bland--Altman agreement of the heart rate from the digitized rhythm strip with the value printed by the GE device (solid: bias; dashed: 95\% limits of agreement). The two points beyond $\pm$40\,bpm are digitization failures: tall T waves counted as beats (above) and a photograph showing only part of the rhythm strip (below). (b) AUROC per superclass against the device's diagnosis for the plain and the digitization-robust GE-layout classifier. Classes with fewer than 10 positive or negative sheets are not scored (n/a: HYP among the well-digitized sheets), so that macro average covers four classes.}
\label{fig:external}
\end{figure*}

Moving from digital PTB-XL recordings to photographed paper printouts tests both external diagnostic generalization and whether
an electrode-trained denoiser helps when distortions come from digitization rather than electrode contact
(Figs.~\ref{fig:cohort}--\ref{fig:external}, Table~\ref{tab:bd}). Of 218 GE sheets, 154 were usable; for SE-12 sheets, 31 of 177
evaluated (2 sheets reserved for method tuning) with our method against 12 with a classical one. Heart rate from the digitized rhythm strip agreed with the printed device value (114
printouts; bias 0.0\,bpm, 95\% limits of agreement $-$11.7 to 11.7; ICC 0.95, 0.88--1.00). The two disagreements beyond
$\pm$40\,bpm, both kept in these statistics, have identified causes: on one printout ($+$45\,bpm) the rate estimator also counted
tall T waves as beats, and the photograph of the other ($-$41\,bpm) shows only about 6.5\,s of the 10-s rhythm strip, which the
digitizer stretched to 10\,s. Interval biases against the printed values were small, and digitization added little beyond the error of single-lead
delineation (\ref{app:intervals}). Against the machines' diagnoses, the
digitization-robust GE classifier reached a macro AUROC of 0.836 (0.793--0.881) on 126 printouts (five superclasses) and 0.865 (0.807--0.913) on the 89
well-digitized ones (four superclasses; hypertrophy had too few cases to be scored); the plain GE-layout classifier reached 0.753. On 116 labeled SE-12 printouts the best pipeline reached 0.769
(three superclasses), limited by digitization. Only 17 of these 116 printouts met the usability criterion, with positive cases in
two superclasses, too few for a separate analysis of well-digitized sheets: the six limb leads of the 12$\times$1 layout are printed
in tightly packed rows whose traces cross, so the SE-12 classifiers were made robust to distorted and missing leads instead of
discarding most sheets. Denoising changed no pipeline's AUROC (CAG-UNet $-$ input from $-$0.004 to $-$0.0005, every interval including zero).

\begin{table*}[!tbp]
\centering
\small
\setlength{\tabcolsep}{4pt}
\caption{External cohort of photographed paper ECGs (exploratory): classification against the machines' diagnoses (macro AUROC [95\% CI]). GE: one photograph per printout; the average covers five superclasses, except four (without HYP) for the well-digitized sheets. SE-12: labeled printouts, one photograph each, digitizer-tuning sheets excluded; average over HYP, NORM and STTC.}
\label{tab:bd}
\begin{adjustbox}{max width=\linewidth}
\begin{tabular}{llcl}
\toprule
Sheets & Classifier & $n$ & Macro AUROC \\ \midrule
GE, all labeled & plain GE-layout & 126 & 0.753 [0.697, 0.810] \\
GE, all labeled & digitization-robust GE-layout & 126 & 0.836 [0.793, 0.881] \\
GE, well digitized & digitization-robust GE-layout & 89 & 0.865 [0.807, 0.913] \\
SE-12 & frozen 10-s & 116 & 0.715 \\
SE-12 & digitization-robust 10-s & 116 & 0.768 \\
SE-12 & lead-quality-aware & 116 & 0.769 \\
\bottomrule
\end{tabular}
\end{adjustbox}
\end{table*}

\subsection{Computational cost}
Table~\ref{tab:cost} lists model sizes and CPU inference times for one 10-s 12-lead record. CAG-UNet has 627,346 parameters, 10\%
more than the Base U-Net, and takes 201\,ms per record on a desktop CPU (4 threads), against 24\,ms for the U-Net. The difference is due to the five full-resolution Monte Carlo passes of the corruption estimator rather than to the trunk; the
Base U-Net runs them too, although it does not use their output. At about 0.2\,s per 10\,s of
signal, all models are fast enough for offline and near-real-time processing; fewer Monte Carlo passes would trade uncertainty
estimation for speed.

\begin{table}[!htbp]
\centering
\small
\setlength{\tabcolsep}{4pt}
\caption{Model size and CPU inference time for one 10-s 12-lead record (desktop CPU, 4 threads; the four U-Net variants include five Monte Carlo passes of the corruption estimator).}
\label{tab:cost}
\begin{adjustbox}{max width=\linewidth}
\begin{tabular}{lrr}
\toprule
Model & Parameters & Time per record (ms) \\ \midrule
Base U-Net & 571,552 & 185 \\
Multi-task U-Net & 572,630 & 191 \\
Concat-conditioned U-Net & 576,098 & 193 \\
CAG-UNet (proposed) & 627,346 & 201 \\
U-Net & 517,292 & 24 \\
CBAM-DAE & 216,804 & 110 \\
\bottomrule
\end{tabular}
\end{adjustbox}
\end{table}

\section{Discussion}
\label{sec:discussion}

\subsection{The training noise determines what a denoiser can remove}
The clearest finding is the near-complete specialization of every model to its training noise. A denoiser trained on additive NSTDB
noise, the default of the literature \cite{romero2021,chorney2023,li2024descod}, removed almost none of the electrode-level
artifacts, and a dipole-trained denoiser made additive noise worse. Benchmark results obtained on one simulated noise therefore say
little about performance on another, and comparisons between methods trained on different noise conventions can be misleading. On
real recordings, electrode-level training removed more noise than additive training in two different architectures, and the
component ablation attributes the gain mainly to lead-off and WCT propagation, the mechanisms that additive models cannot produce.
Dipole-level noise, equally realistic by summary statistics, transferred much less, which shows that matching noise statistics is
not sufficient: the spatial structure of how artifacts reach the leads matters. The absolute effect on real noise was modest, as
expected because annotated PTB-XL noise is mostly mild, but it was consistent and about four times the minimum detectable effect.
A related pattern appeared in the external paper-ECG cohort, whose digitized traces carry camera and tracking distortions rather
than electrode faults: the electrode-trained denoisers did not improve classification of the SE-12 sheets, whereas training the GE
classifier on digitization-like distortions raised its macro AUROC from 0.753 to 0.836 (0.865 on well-digitized sheets, over four
superclasses).

\subsection{Using the corruption estimate: gain and trade-off}
CAG-UNet lowered reconstruction error by 4--9\% against baselines with the same trunk and training protocol (the Base U-Net as the architectural control; the
U-Net with its own mean-squared-error loss), and
the three-seed ablation located the gain in the gated and modulated conditioning, trained end to end; neither unconnected
corruption heads nor concatenating the detached estimate produced it.
Its corruption output is useful in its own right: it ranks the noisy leads of a real recording correctly 78\% of the time, is
calibrated on simulated noise, and supports a selective strategy in which trusted leads are kept and only untrusted ones are
reconstructed, in the spirit of noise-aware processing \cite{rahman2025blind,hu2024lunet}. The ablations also revealed a trade-off:
heads not shaped by the reconstruction loss localized real noise slightly better. A detached corruption head is therefore better
suited to quality control on its own, such as flagging leads for re-recording, whereas the end-to-end conditioning of CAG-UNet is
preferable when the reconstructed waveform is the goal.

\subsection{What did not improve}
On real noise, CAG-UNet removed slightly less beat-to-beat noise than the electrode-trained U-Net (+0.0053, 0.0027--0.0078), no model
improved the classifier on real noise, no signal met the IEC interval tolerances, and denoising did not help photographed ECGs, whose
errors come from digitization rather than from electrode artifacts. These results bound the claims: electrode-level simulation
improves robustness under simulated artifacts and transfers partially to real noise, but restoring diagnostic information from real
noisy recordings remains open.

Two further results need context. First, the smaller real-noise gain of CAG-UNet than of the U-Net goes with low corruption
estimates on mostly mild annotated noise (about 0.02 in the record of Fig.~\ref{fig:realmap}); a plausible explanation, which we did
not test directly, is that CAG-UNet changes mildly corrupted signals less. This agrees with simulated electrode noise, where it
added the least error in the mildest severity octile (4.2\,$\mu$V against 4.4--9.7\,$\mu$V for the other models and 2.6\,$\mu$V at
the input) and gained most over the U-Net in the most severe octile (12.5\% lower RMSE; Fig.~\ref{fig:detail}b), and with the QRS
amplitude it kept on real noise (0.999 against 0.998 for the electrode-trained Base U-Net and U-Net). Second, its lead-consistency
residual (0.90\,$\mu$V) exceeds that of the electrode-trained multi-lead U-Net (0.29\,$\mu$V; input 0.28\,$\mu$V), as do the
residuals of all four variants with the corrected/completed blend head (0.90--1.18\,$\mu$V; Table~\ref{tab:real}). Nothing in that
head constrains the 12 outputs to satisfy the lead relations, and its independent per-lead, per-sample weights are a likely source
of the violation, which our experiments did not isolate: the variants also differ from the U-Net in their loss, and the
additive-trained U-Net reaches 0.78\,$\mu$V. In an analysis added after the test (\ref{app:projection}), we projected each
output orthogonally onto the column space of $\mathbf{L}$, which contains every 12-lead signal that satisfies the Einthoven and
Goldberger relations. The projection removed the violation for every model (0.00\,$\mu$V), lowered CAG-UNet's per-record RMSE
slightly (22.25 to 22.19\,$\mu$V; $-$0.061, $-$0.075 to $-$0.048), kept its advantage over the Base U-Net and the U-Net
($-$0.95 and $-$2.12\,$\mu$V after projection) and left the real-noise beat residual ratio and QRS amplitude unchanged. Because it
is a fixed linear map, it can be added to any 12-lead denoiser without retraining.

\subsection{Clinical relevance}
For deployment, two properties matter. First, the corruption map gives clinicians and downstream algorithms an explicit indication
of which leads and segments were repaired or remain unreliable, instead of a silently altered trace. Second, the models run in about
0.2\,s per 10-s record on a CPU, which is compatible with offline review and near-real-time monitoring. The external cohort
shows that phone photographs of paper ECGs from a South Asian hospital can be digitized and classified by a PTB-XL-trained model made
robust to photo distortions, reaching a macro AUROC of 0.836--0.865 against the machines' diagnoses; this extends recent digitization
work \cite{reyna2024,patchecg2025} to two device layouts and to agreement with device measurements.

\section{Limitations}
\label{sec:limits}
\textit{Data and ground truth.} All models were trained on one database, and the real-noise measures are reference-free proxies;
paired recordings with deliberately induced electrode faults would allow the effect on real artifacts to be measured directly. The
simulator's mixture and severity were tuned on development data, but its contact, lead-off and reversal constants are plausible
ranges rather than measurements of electrode hardware.

\textit{Experimental scope.} Several models and the simulator component ablation were trained with a single seed, and the
record-level intervals do not include seed-to-seed variation, which for the U-Net variants was of the order of 1\,$\mu$V. Recent
diffusion denoisers \cite{li2024descod,li2026tfcdiff} were not retrained under our protocol, so we make no claim of superiority over
them. The planned non-inferiority margin was never fixed, so only superiority was tested, and the per-record RMSE replaced the pooled
RMSE as the primary metric after validation, as stated in Section~\ref{sec:stats}.

\textit{External cohort.} The Bangladeshi analyses are exploratory. Their reference values and labels are the device algorithms'
outputs read from images, not cardiologists' reads; 66 photographs show repeated printouts; and SE-12 digitization was usable
for a minority of sheets.

\section{Conclusion}
\label{sec:conclusion}
Clinical ECG artifacts arise at the skin--electrode interface and reach the leads through the lead equations, so denoisers should
be trained on artifacts simulated at the electrodes. Across four training noise models, denoisers removed
almost only the noise they were trained on, and electrode-level training removed more real noise than additive training in two
architectures. CAG-UNet, which estimates where a recording is corrupted and uses that estimate through gating and feature-wise
modulation, reconstructed electrode-level artifacts better than identically trained baselines, and its estimate pointed to the noisy
leads of real recordings. Reconstruction restored diagnostic information under simulated artifacts but not under real noise, which
marks the next gap to close. Future work will gate the reconstruction by the corruption output so that trusted leads are left
unchanged, fit the simulator to measured electrode data, and extend the external evaluation to further devices and sites.

\section*{Ethics statement}
PTB-XL and PTB-XL+ are public, de-identified databases used under their licenses \cite{wagner2020,strodthoff2023}. The Bangladeshi
cohort was collected under the approval of the SUST Research Ethics Board, Shahjalal University of Science and Technology, Sylhet,
Bangladesh (Ref. SREB/SAST/CSE/03(2026), 30 June 2026; School Ethics Review Committee Ref. AST-341/313, 16 June 2026). The ECG
reports were photographed with the permission of the hospital and used for research in accordance with this approval and the
approved application; no patient was identified, and all images were de-identified before analysis.

\section*{Data availability}
The Bangladeshi cohort (de-identified images, digitized signals, device measurements and repeat-photo groups) is available on Zenodo
(\url{https://doi.org/10.5281/zenodo.24643058}) to researchers on request under restricted access, in line with the ethics approval.
The code, simulator, per-record result files and trained models are publicly available at
\url{https://github.com/sanjoydasjoy/cag-unet-ecg} (trained models in release v1.0.0). PTB-XL and PTB-XL+ are available on
PhysioNet \cite{goldberger2000}.

\section*{CRediT authorship contribution statement}
\textbf{Sanjoy Das Joy:} Conceptualization, Methodology, Software, Validation, Formal analysis, Investigation, Resources, Data
curation, Writing -- original draft, Writing -- review \& editing, Visualization, Project administration.
\textbf{Arfatul Islam Asif:} Methodology, Software, Validation, Formal analysis, Investigation, Resources, Data curation,
Writing -- review \& editing, Visualization.
\textbf{Unayes Ahmed Khan:} Methodology, Software, Validation, Formal analysis, Investigation, Resources, Data curation,
Writing -- review \& editing, Visualization.
\textbf{Anupam Kumar Bairagi:} Writing -- review \& editing.
\textbf{Abdullah Al Noman:} Methodology, Validation, Formal analysis, Resources, Writing -- review \& editing, Supervision.
\textbf{Mohammad Shahidur Rahman:} Methodology, Validation, Formal analysis, Resources, Writing -- review \& editing,
Supervision.

\section*{Declaration of competing interest}
The authors declare that they have no known competing financial interests or personal relationships that could have appeared to
influence the work reported in this paper.

\section*{Funding}
This research did not receive any specific grant from funding agencies in the public, commercial, or not-for-profit sectors.

\section*{Declaration of generative AI and AI-assisted technologies in the manuscript preparation process}
During the preparation of this work, the authors used Claude (Anthropic) for language editing and coding assistance. After using this tool, the authors reviewed and edited the content as needed and take full responsibility for the content of the published article.

\appendix

\section{Digitization of the paper ECGs and robust classifiers}
\label{app:digitization}
\setcounter{figure}{0}\setcounter{table}{0}
\begin{figure*}[!tbp]
\centering
\includegraphics[width=1.0\linewidth,height=0.78\textheight,keepaspectratio]{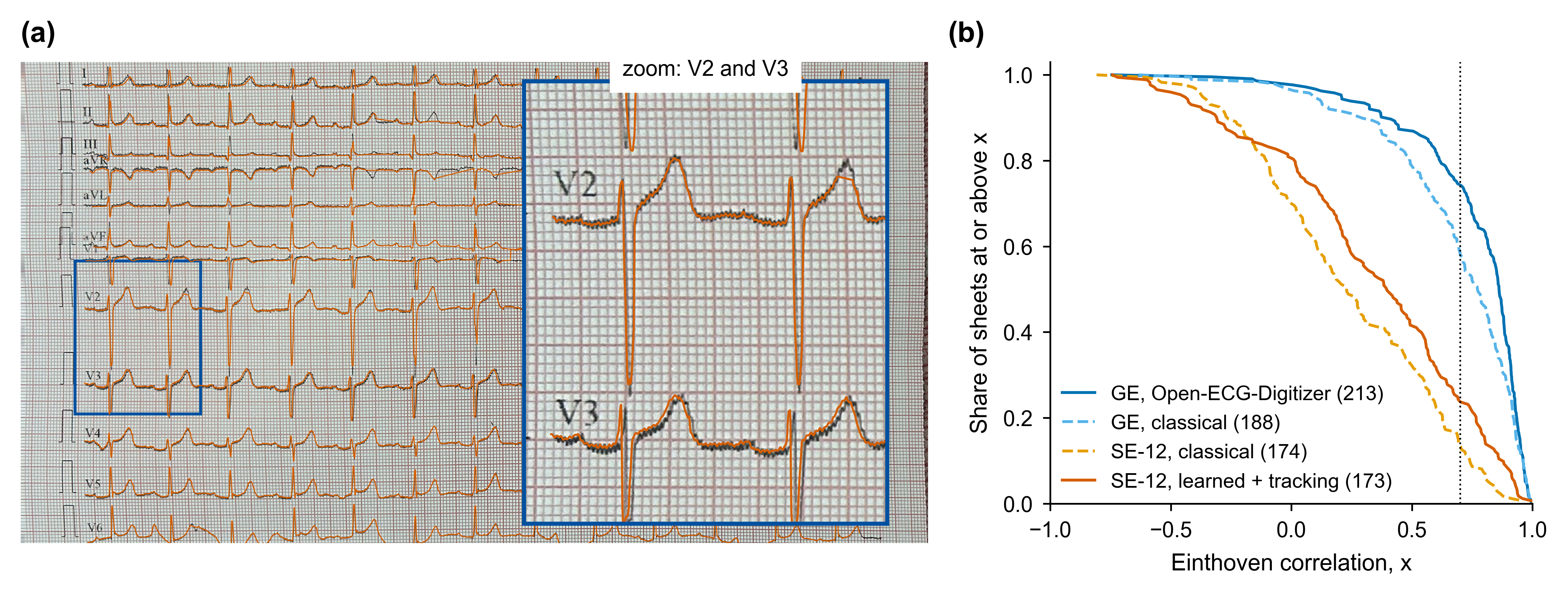}
\caption{Digitization of the photographed paper ECGs. (a) EDAN SE-12 sheet with the digitized traces drawn on top (de-identified; the usable sheet at the median Einthoven correlation), with a zoom on leads V2 and V3; the closely packed limb-lead rows are harder to digitize. (b) Share of sheets reaching at least a given Einthoven correlation (number of sheets with a computable value in parentheses; dotted line: 0.7 usability threshold).}
\label{fig:digitization}
\end{figure*}

For the SE-12 sheets, whose packed limb-lead rows defeated the layout stage of Open-ECG-Digitizer
\cite{stenhede2026}, we used its segmentation network for the trace map, located the twelve rows by calibration-pulse snapping, tracked the six limb-lead
rows jointly by dynamic programming, and filled missing limb-lead samples through the Einthoven and Goldberger relations. Fig.~\ref{fig:digitization} shows a digitized SE-12 sheet and the digitization quality of both
devices.

The digitization-robust classifiers were trained on PTB-XL with random distortions. For the GE layout, each lead group was taken from its own 2.5-s window with a start jitter of up to
$\pm$0.2\,s, followed by a 20-Hz low-pass filter (probability 0.5), a per-lead gain of 0.8--1.2, a per-lead offset (standard
deviation 0.05\,mV) and white noise (standard deviation up to 0.03\,mV). The 10-s SE-12 version used per-lead time shifts of up to
$\pm$40\,ms, a 25-Hz low-pass filter (probability 0.5) and, in each lead with probability 0.3, a gap of 20--200\,ms bridged by
linear interpolation, followed by the same gain, offset and noise. The lead-quality-aware SE-12 pipeline additionally sets to zero,
before classification, every lead with less than 80\% of its samples traced, and all six limb leads when the Einthoven correlation
is below 0.7; its classifier was also trained with random blanking (all limb leads with probability 0.3, or one to three random
leads with probability 0.3).

\section{Interval agreement}
\label{app:intervals}
\setcounter{figure}{0}\setcounter{table}{0}
\textit{PTB-XL.} In an analysis added after the test, against the clean signal's own lead-II intervals, CAG-UNet reduced the median absolute QT error in the most severe octile
from 38 to 12\,ms with the median-beat delineator (wavelet delineator: 72 to 32\,ms), while QRS and PR changed little. No signal,
noisy or reconstructed, met the IEC 60601-2-25 interval tolerances overall, because of the severe-artifact tail and the
delineators' own biases.

\textit{External cohort.} With the median-beat delineator, the biases of the digitized rhythm-strip intervals against the printed values were small (QRS $+$5.4, PR $+$6.0, QT $-$4.9\,ms) and agreement weak (ICC 0.27--0.39), but the mean absolute
differences (QRS 12.7, PR 37.2, QT 43.6\,ms) were close to those of the same delineator on original PTB-XL signals against 12SL
(19.3, 32.0 and 39.1\,ms), so digitization added little beyond single-lead delineation error. A wavelet delineator biased QRS by
$+$67.9\,ms on the digitized traces, which are smoother than PTB-XL; on clean PTB-XL lead II the same delineator differed from 12SL by
$+$22.9\,ms (QRS) and $-$43.7\,ms (QT), identifying the bias as a delineator effect.

\section{Projection onto valid 12-lead signals}
\label{app:projection}
\setcounter{figure}{0}\setcounter{table}{0}
\begin{table}[!htbp]
\centering
\small
\setlength{\tabcolsep}{4pt}
\caption{Projection of the outputs onto valid 12-lead signals (post hoc; electrode-trained models, three seeds, CPU re-run). RMSE: mean per-record RMSE on electrode-level test noise (1,652 records) and paired difference of projected minus unprojected (bootstrap over records). Lead consistency: median over the 517 real-noise test records.}
\label{tab:projection}
\begin{adjustbox}{max width=\linewidth}
\begin{tabular}{lccccc}
\toprule
Model & \multicolumn{2}{c}{RMSE ($\mu$V)} & Difference & \multicolumn{2}{c}{Lead cons. ($\mu$V)} \\
 & raw & proj. & [95\% CI] & raw & proj. \\ \midrule
CAG-UNet & 22.25 & 22.19 & $-$0.061 [$-$0.075, $-$0.048] & 0.89 & 0.00 \\
Base U-Net & 23.19 & 23.14 & $-$0.048 [$-$0.059, $-$0.039] & 1.01 & 0.00 \\
U-Net & 24.31 & 24.31 & +0.003 [+0.001, +0.006] & 0.29 & 0.00 \\
\bottomrule
\end{tabular}
\end{adjustbox}
\end{table}

Every 12-lead signal that satisfies the Einthoven and Goldberger relations lies in the column space of the electrode-to-lead matrix
$\mathbf{L}$ of Eq.~(\ref{eq:proj}), which has rank 8. The orthogonal projection $\mathbf{P}=\mathbf{L}\mathbf{L}^{+}$ ($\mathbf{L}^{+}$:
Moore--Penrose pseudoinverse) maps each output sample $\hat{\mathbf{x}}_t$ to the nearest valid one, $\mathbf{P}\hat{\mathbf{x}}_t$; it
changes only the six limb leads. If the clean target lies in this space, projection cannot increase the error of any sample, because
$\lVert\mathbf{P}\hat{\mathbf{x}}_t-\mathbf{x}_t\rVert=\lVert\mathbf{P}(\hat{\mathbf{x}}_t-\mathbf{x}_t)\rVert\le\lVert\hat{\mathbf{x}}_t-\mathbf{x}_t\rVert$.
The device-filtered PTB-XL targets lie in it up to a small residual (median 0.13\,$\mu$V RMS per record, maximum 8.7\,$\mu$V). The
electrode-trained CAG-UNet, Base U-Net and U-Net (three seeds each) were re-run on the electrode-level test noise and the real-noise
test set under the test conditions, on a CPU; the mean unprojected RMSE of every model and seed matched the test run to 0.01\,$\mu$V, and the
real-noise measures agreed to within 0.01\,$\mu$V. Table~\ref{tab:projection} compares the outputs before and after projection; the median real-noise beat residual ratio was
unchanged (0.990, 0.988 and 0.986). Projection made 1.2\% of
CAG-UNet's records slightly worse.

\footnotesize
\setlength{\bibsep}{0pt plus 0.3ex}

\end{document}